\documentclass[10pt,journal,compsoc]{IEEEtran}
\usepackage{amsmath,amssymb,amsthm,bm}
\usepackage{booktabs,array,multirow}
\usepackage{algorithm,algorithmic}
\usepackage{graphicx}\graphicspath{{figures/}}
\usepackage[dvipsnames]{xcolor}
\usepackage{tikz}\usetikzlibrary{positioning,arrows.meta,calc}
\usepackage{pifont}
\usepackage{placeins}
\usepackage{threeparttable}
\usepackage[nocompress]{cite}
\usepackage[colorlinks=true,linkcolor=MidnightBlue,citecolor=MidnightBlue,urlcolor=MidnightBlue,filecolor=MidnightBlue]{hyperref}
\usepackage[nameinlink]{cleveref}

\newtheorem{theorem}{Theorem}\newtheorem{proposition}{Proposition}\newtheorem{corollary}{Corollary}
\newtheorem{assumption}{Assumption}
\crefname{figure}{Fig.}{Figs.}\Crefname{figure}{Fig.}{Figs.}
\crefname{table}{Table}{Tables}\crefname{section}{Section}{Sections}\crefname{algorithm}{Algorithm}{Algorithms}
\crefname{theorem}{Theorem}{Theorems}\crefname{proposition}{Proposition}{Propositions}\crefname{lemma}{Lemma}{Lemmas}
\crefname{corollary}{Corollary}{Corollaries}\crefname{assumption}{Assumption}{Assumptions}
\crefformat{equation}{(#2#1#3)}\crefrangeformat{equation}{(#3#1#4)--(#5#2#6)}

\newcommand{\Method}{LSPC}
\newcommand{\KT}{K_{\mathrm{T}}}\newcommand{\Keff}{K_{\mathrm{eff}}}
\newcommand{\cP}{\mathcal{P}}\newcommand{\cA}{\mathcal{A}}\newcommand{\cY}{\mathcal{Y}}
\newcommand{\Sh}{\hat{\mathcal{S}}}\newcommand{\PT}{P_{\mathrm{T}}}\newcommand{\E}{\mathbb{E}}\newcommand{\KL}{\mathrm{KL}}
\newcommand{\cm}{\ding{51}}\newcommand{\xm}{\ding{55}}
\newcommand{\gain}[1]{{\scriptsize\color{teal}#1}}
\newcommand{\inner}[2]{\langle #1,#2\rangle}
\DeclareMathOperator*{\argmax}{arg\,max}
\newcolumntype{L}[1]{>{\raggedright\arraybackslash}p{#1}}
\definecolor{cB}{HTML}{257DE0}\definecolor{cO}{HTML}{F47230}\definecolor{cG}{HTML}{8A8A8A}

\hypersetup{pdftitle={Rare or Absent? Label-Shift Correction for Source-Free Domain Adaptation with Possibly Missing Classes},pdfauthor={Yan Chai Hum, Wenfeng Fan, Jing Jie Tan, Hamam Mokayed, Lei Liu, Wun-She Yap, Yoong Choon Chang}}
\renewcommand{\topfraction}{.98}\renewcommand{\textfraction}{.02}
\makeatletter
\long\def\@IEEEtitleabstractindextextbox#1{\parbox{0.922\textwidth}{#1}}
\long\def\IEEEcompsocitemizethanks#1{\relax\@IEEEbreakcompsocthanksitemfalse\footnotemark
    \protected@xdef\@thanks{\@thanks
        \protect\footnotetext[\the\c@footnote]{\itshape\protect\@IEEEtriggeroneshotfootnoterule
        {\let\IEEEiedlistdecl\relax\protect\begin{IEEEitemize}[\protect\@IEEEsetupcompsocitemizelist]\ignorespaces#1\relax
        \protect\end{IEEEitemize}}\protect\vspace{-1\baselineskip}\protect\noindent\protect\mbox{}}}}
\let\firstmaketitle\maketitle \let\first@maketitle\@maketitle \let\firstthanks\thanks
\newcommand{\restoretitle}{\let\maketitle\firstmaketitle \let\@maketitle\first@maketitle \let\thanks\firstthanks}
\makeatother
\begin{document}
\bstctlcite{BSTcontrol}
\title{Rare or Absent? Label-Shift Correction for\\ Source-Free Domain Adaptation with\\ Possibly Missing Classes}
\author{Yan~Chai~Hum,~\IEEEmembership{Senior~Member,~IEEE,} Wenfeng~Fan, Jing~Jie~Tan, \\ Hamam~Mokayed,~\IEEEmembership{Member,~IEEE,} Lei~Liu,~\IEEEmembership{Member,~IEEE,} \mbox{Wun-She}~Yap, and~Yoong~Choon~Chang%
\IEEEcompsocitemizethanks{%
\IEEEcompsocthanksitem Y. C. Hum, W. Fan, \mbox{W.-S.}~Yap, and Y. C. Chang are with the Lee Kong Chian Faculty of Engineering and Science, Universiti Tunku Abdul Rahman, Jalan Sungai Long, Bandar Sungai Long, Kajang, 43000 Selangor, Malaysia (e-mail: humyc@utar.edu.my; 2504583@1utar.my; yapws@utar.edu.my; ycchang@utar.edu.my).
\IEEEcompsocthanksitem J. J. Tan is with the Saw Swee Hock School of Public Health, National University of Singapore, Singapore (e-mail: tanjingjie@nus.edu.sg).
\IEEEcompsocthanksitem H. Mokayed is with the Department of Computer Science, Electrical and Space Engineering, Lule\aa{} University of Technology, 971 87 Lule\aa, Sweden (e-mail: hamam.mokayed@ltu.se).
\IEEEcompsocthanksitem L. Liu is with the Guangzhou Institute of Technology, Xidian University, Guangzhou 510555, China (e-mail: leiliu@xidian.edu.cn).
\IEEEcompsocthanksitem ORCID: \mbox{0000-0002-9657-8311} (Y. C. Hum); \mbox{0009-0009-1041-0787} (W. Fan); \mbox{0009-0003-7249-0483} (J. J. Tan); \mbox{0000-0001-6158-3543} (H. Mokayed); \mbox{0000-0001-8173-0408} (L. Liu); \mbox{0000-0002-0007-6174} \mbox{(W.-S. Yap)}; \mbox{0000-0002-4065-1639} \mbox{(Y. C. Chang)}.}%
\thanks{Corresponding author: Yan Chai Hum. This article has supplementary material, included after the references, with proofs, training details and further results.}%
\thanks{This work has been submitted to the IEEE for possible publication. Copyright may be transferred without notice, after which this version may no longer be accessible.}}
\markboth{Preprint}{Preprint}

\IEEEtitleabstractindextext{%
\begin{abstract}
Source-free domain adaptation (SFDA) adapts a trained model to a new domain using only unlabelled target images. Nearly all SFDA methods, including those guided by vision--language models (VLMs), assume that every class known to the model also occurs in the target. In deployment this is rarely guaranteed, and the model is not told whether classes are missing or which ones. Under these conditions, six published methods assign on average 11--53\% of their predictions to classes that do not occur. A main cause is the class-balance term used in training, which makes rare and absent classes look alike. Our method, LSPC, treats this error as label shift with unknown support and corrects it after adaptation, without source data or retraining. The unadapted VLM, never trained with a balance term, decides which classes exist. The adapted model then estimates their frequencies. LSPC is method-agnostic: it can be added to any SFDA method that outputs class probabilities. With one fixed setting, it improves all six methods, with or without VLM guidance, on all 21 partial-set tasks of Office-Home, DomainNet-126 and VisDA-C, by about 12 accuracy points on average. On the 20 tasks with complete targets, it changes no prediction. Code and saved outputs are available at \url{https://github.com/UTARSL1/LSPC}.
\end{abstract}
}
\maketitle
\pdfbookmark[0]{Main Manuscript}{part.main}
\IEEEdisplaynontitleabstractindextext

\IEEEraisesectionheading{\section{Introduction}\label{sec:intro}}
\IEEEPARstart{D}{eep} networks lose accuracy when the images they meet after deployment differ from those they were trained on, and labelling new images for every deployment is rarely affordable. Unsupervised domain adaptation transfers what was learned on a labelled source domain to an unlabelled target domain~\cite{courty2017ot,long2019transferable,zhang2022multiclass}. Source-free domain adaptation (SFDA) does so with the trained model alone, because the source images may be private, too large to move, or no longer available~\cite{liang2020shot,liang2022shotpp,li2024sfdasurvey}. Early methods let the source network teach itself~\cite{liang2020shot,yang2021nrc,yang2022aad,lee2022cowa}. Recent ones add a frozen vision--language model (VLM) such as CLIP~\cite{radford2021clip} as a second teacher~\cite{tang2024difo,zhang2024colearnpp,tang2025prode,lee2025duet,han2026vsfot,tang2026difopp}. Accuracy on Office-Home has since risen from about 73\%~\cite{tang2024tpds} to 83--87\%~\cite{tang2024difo,tang2025prode,zhang2024colearnpp}. Methods that share a backbone now differ by only a point or two.

All of these results assume that the target contains every class the source model knows. Consider a wildlife model that was trained on several hundred species and is now installed on the camera traps of one reserve. Only some of the species live there, and nobody can tell the model which ones, since finding out is often the reason for installing the cameras. Of those that do, some pass the cameras every night and others only now and then. A product recogniser moved to a smaller shop is in the same position. The label set of such a target is \emph{unknown}: the model does not know which classes are missing, how many, or whether any are.

Targets that lack some of the source classes are called \emph{partial-set}~\cite{cao2018san,cao2018pada,cao2023big}. They have been studied mainly with access to the source data, where source classes that appear irrelevant can be given less weight during training. Without source data, the usual remedies ask for information that a deployed model does not have. The partial-set mode of SHOT switches off the class-balance term of its objective and prunes small clusters~\cite{liang2020shot}, and that of \mbox{CoWA-JMDS} drops classes with a low estimated count~\cite{lee2022cowa}. To switch such modes on, a user must know \emph{that} classes are missing. To mask the outputs, a user must also know \emph{which}. Recent VLM-guided methods do run on partial-set targets without such information~\cite{tang2024difo,tang2025prode,tang2026difopp,tang2026causalda,li2026lfm}, but they report accuracy only. We ask what errors these methods make there, and whether the unlabelled target alone is enough to correct them afterwards.

\begin{figure*}[t]
\centering\includegraphics[width=\textwidth]{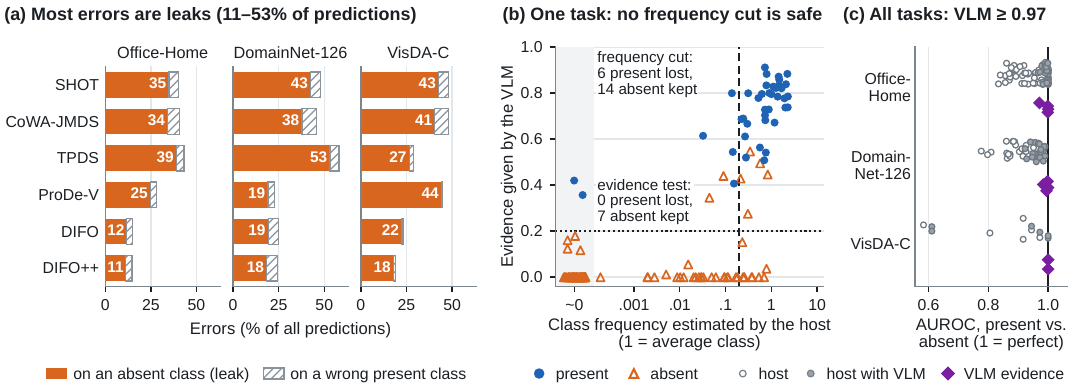}
\caption{\textbf{Most errors fall on absent classes, and the class frequencies of the host do not reliably separate these from rare ones.} (a) Errors of six published SFDA methods (default settings) on partial-set targets, averaged over the tasks of each benchmark. Numbers: share of predictions on absent classes. (b)~DIFO on \mbox{DomainNet-126} sketch$\to$painting. Markers: the 126 classes, 40 of them present; grey strip: almost no mass. No cut on the frequency estimated by the host separates the two groups (dashed: the cut fixed on development data). The threshold of 0.2 on the evidence of the unadapted VLM (dotted) loses no present class. (c) Ranking of present above absent classes (1 is perfect) by the frequency of the host (circles, one per host--task pair; filled: host guided by a VLM) and by the evidence of the VLM (diamonds, one per target).}
\label{fig:motivation}
\end{figure*}

Most of the errors are of one kind. We ran six published SFDA methods (SHOT~\cite{liang2020shot}, \mbox{CoWA-JMDS}~\cite{lee2022cowa}, TPDS~\cite{tang2024tpds}, \mbox{ProDe-V}~\cite{tang2025prode}, DIFO~\cite{tang2024difo} and DIFO++~\cite{tang2026difopp}) in their default settings on partial-set targets, and 11--53\% of their predictions went to classes that are absent (\cref{fig:motivation}(a)). We call this \emph{absent-class leakage}. A main cause is the balance term in most SFDA objectives, which favours a uniform average prediction over all classes~\cite{liang2020shot,ji2019iic}, even absent ones.

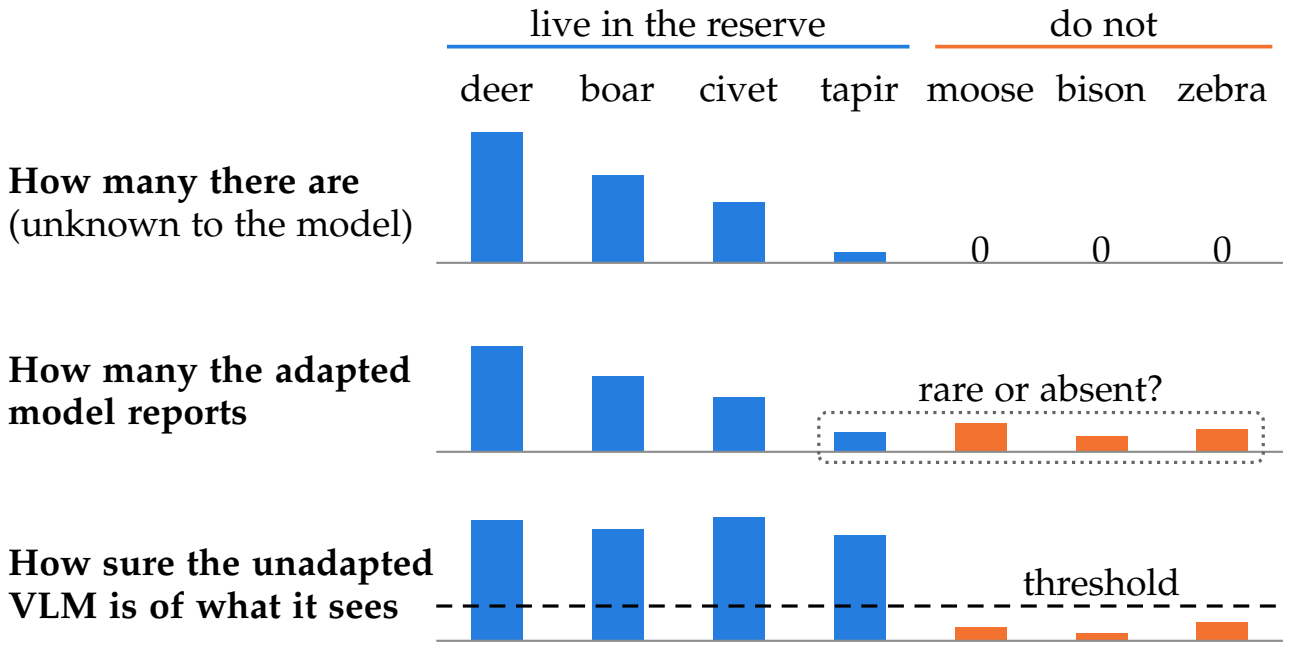
\begin{figure}[t]
\centering\begin{tikzpicture}[font=\scriptsize]
 \def\dx{.8}\def\xo{3.3}
 \foreach \i/\n in {0/deer,1/boar,2/civet,3/tapir,4/moose,5/bison,6/zebra}{\node[anchor=base] at (\xo+\i*\dx,3.62) {\n};}
 \draw[cB,line width=.7pt] (\xo-.33,3.98) -- (\xo+3*\dx+.33,3.98) node[midway,above,inner sep=1.5pt,text=black] {live in the reserve};
 \draw[cO,line width=.7pt] (\xo+4*\dx-.3,3.98) -- (\xo+6*\dx+.33,3.98) node[midway,above,inner sep=1.5pt,text=black] {do not};
 \foreach \i/\h in {0/.86,1/.58,2/.4,3/.07}{\fill[cB] (\xo+\i*\dx-.17,2.55) rectangle ++(.34,\h);}
 \foreach \i in {4,5,6}{\node[inner sep=0pt] at (\xo+\i*\dx,2.64) {0};}
 \draw[black!45] (\xo-.4,2.55) -- (\xo+6*\dx+.4,2.55);
 \node[anchor=west,align=left] at (-.05,2.93) {\textbf{How many there are}\\(unknown to the model)};
 \foreach \i/\h in {0/.7,1/.5,2/.36,3/.13}{\fill[cB] (\xo+\i*\dx-.17,1.3) rectangle ++(.34,\h);}
 \foreach \i/\h in {4/.19,5/.1,6/.15}{\fill[cO] (\xo+\i*\dx-.17,1.3) rectangle ++(.34,\h);}
 \draw[black!45] (\xo-.4,1.3) -- (\xo+6*\dx+.4,1.3);
 \node[anchor=west,align=left] at (-.05,1.68) {\textbf{How many the adapted}\\\textbf{model reports}};
 \draw[black!60,densely dotted,rounded corners=1.5pt,line width=.6pt] (\xo+3*\dx-.27,1.23) rectangle (\xo+6*\dx+.27,1.56);
 \node[anchor=south,inner sep=1.5pt] at (\xo+4.5*\dx,1.57) {rare or absent?};
 \foreach \i/\h in {0/.8,1/.74,2/.82,3/.7}{\fill[cB] (\xo+\i*\dx-.17,.05) rectangle ++(.34,\h);}
 \foreach \i/\h in {4/.09,5/.05,6/.12}{\fill[cO] (\xo+\i*\dx-.17,.05) rectangle ++(.34,\h);}
 \draw[black!45] (\xo-.4,.05) -- (\xo+6*\dx+.4,.05);
 \draw[densely dashed,line width=.6pt] (\xo-.4,.28) -- (\xo+6*\dx+.4,.28);
 \node[anchor=south,inner sep=1.5pt] at (\xo+5*\dx,.29) {threshold};
 \node[anchor=west,align=left] at (-.05,.43) {\textbf{How sure the unadapted}\\\textbf{VLM is of what it sees}};
\end{tikzpicture}

\caption{\textbf{Why rare and absent classes are confused.} A schematic example with a wildlife model that is adapted to one reserve. The adapted model reports the rare tapir about as often as species that do not live there, so no cut on these counts is safe. The unadapted VLM is sure of the few tapirs that it sees and never sure that it sees a bison. \Cref{fig:motivation} shows the same effect on measured data.}
\label{fig:teaser}
\end{figure}

The adapted model, which we call the \emph{host}, usually gives absent classes less mass than present ones. One could therefore rank the classes by their estimated frequency and cut the list somewhere, but no cut is safe. The host gives a species that is seen now and then about as much mass as one that is not there at all (\cref{fig:teaser}). A cut that removes the absent species also removes the rare one, and every image of it is then misclassified. \Cref{fig:motivation}(b) shows this on real data.

We treat this leakage as a form of label shift. Adaptation aligns the appearance of the classes and leaves their frequencies uncorrected, and the balance term gives the host the prior of a target in which every class is present. The correct prior has exact zeros. To estimate it we must know \emph{which classes exist} and \emph{how frequent they are}, and we put these two questions to different models. The adapted host supplies the frequencies. It is a poor judge of existence because its training objective works against empty classes. The VLM in its original, \emph{unadapted} form was never trained under this constraint. If we look at how confident it is about a class, and not at how many images it assigns to that class, it separates present from absent classes almost perfectly, rare classes included (\cref{fig:motivation}(b) and (c)).

The resulting method, label-shift prior correction (\Method{}), is applied after adaptation and needs neither source data nor training. It tests each class for existence with the zero-shot predictions of the VLM, estimates the frequencies of the remaining classes by maximum likelihood from the predictions of the host, and re-labels the target with Bayes' rule. If only a small share of the classes fails the test, the target is treated as complete and the host is returned unchanged. Our contributions are as follows.\looseness=1
\begin{itemize}
\item We measure absent-class leakage for six published methods on three benchmarks, find that it is their dominant failure when the label set is unknown, and explain why discarding infrequent classes does not remove it.
\item We formulate the problem as label shift with unknown support and prove three results. Optimal predictions under a balance term keep mass on absent classes. The number of images that claim a class governs the sampling error of the evidence test. Estimating the prior on the support is a concave problem, and its first expectation--maximisation (EM) step gives the class weights of partial domain adaptation. We also bound the risk of errors in the support and in the frequencies.
\item \Method{} takes existence from the VLM and frequency from the host. To our knowledge, it is the first post-hoc, method-agnostic correction for SFDA that identifies the missing classes. It can be added to any SFDA method that outputs class probabilities, with the same two constants for all hosts and benchmarks.
\item With six hosts on 21 partial-set and 20 complete tasks, \Method{} improves every host on every partial-set task and raises per-class accuracy on the long-tailed \mbox{DomainNet-126} by 10.1 points on average. It changes no prediction on the complete targets. We also report where it does not help, and why.
\end{itemize}

\section{Related Work}\label{sec:related}
\subsection{Source-free domain adaptation}
The first source-free methods adapted the source network on its own. SHOT~\cite{liang2020shot,liang2022shotpp} keeps the source classifier fixed and maximises the mutual information between images and predictions. Later work added neighbourhood consistency~\cite{yang2021nrc,yang2022aad}, contrastive memory~\cite{huang2021hcl,chen2022adacontrast}, reliability weighting~\cite{lee2022cowa,yi2023sfdanoisy} and a search over target prediction distributions~\cite{tang2024tpds}. The strongest current methods also learn from a frozen VLM or generative model~\cite{tang2024difo,zhang2024colearnpp,tang2025prode,lee2025duet,dptm2025,han2026vsfot,tang2026difopp,tarashima2025vilaad}, and several recent analyses bound the target risk~\cite{mitsuzumi2024theory,zhu2025revisiting,xu2025ucon}. These methods decide in different ways \emph{which label} an image should receive. By default they all treat every source class as a valid answer, and their partial-set results mostly reuse the closed-set objective~\cite{tang2024difo,tang2025prode,xu2025ucon,tang2026difopp,tang2026causalda}. Imbalance-aware variants~\cite{li2021isfda,tejero2024sfdacds} handle skewed class frequencies but assume a complete label set.

\subsection{Partial-set, open-set and universal adaptation}
When source data are available, partial domain adaptation gives less weight to source classes that seem irrelevant to the target~\cite{cao2018san,zhang2022multiclass,cao2023big}. PADA~\cite{cao2018pada} and BA$^3$US~\cite{liang2020ba3us} weight each class by its average target prediction, which is exactly one EM step of the estimator used here (\cref{cor:pada}). Reweighting the balance term by pseudo-label counts~\cite{rafiee2025pd} or flattening its target~\cite{liang2021umad} softens the balance assumption but does not decide which classes are absent. Open-set and universal methods~\cite{busto2020openset,you2019uan,kundu2020usfda} such as GLC~\cite{qu2023glc} and LEAD~\cite{qu2024lead}, as well as training-free filtering for VLMs~\cite{li2026beyond}, reject target \emph{images} whose class the source does not know. We look for source \emph{classes} that have no image in the target. GLC also lowers the weight of source classes that the target claims with little confidence. This is close in spirit to our evidence score, but it acts during training, relies on the model under adaptation and does not decide whether a class is absent. DADA~\cite{wang2025dada} makes this decision by counting confident predictions, and a recent framework unlearns source-only classes~\cite{wu2026unlearning}, but both retrain the model. Among VLM-based methods, LFM~\cite{li2026lfm} infers whether the target contains unknown classes, but not which source classes are missing, and TLSA~\cite{lee2025tlsa} avoids this step as error-prone.

\subsection{Label shift and long-tailed recognition}
If only the class prior changes between domains, posteriors can be corrected as soon as the new prior is known. The prior can be estimated by EM~\cite{saerens2002adjusting}, by inverting a confusion matrix, as in BBSE~\cite{lipton2018bbse}, or by maximum likelihood with calibration (MLLS)~\cite{alexandari2020mlls,garg2020unified}. Such estimators have been combined with domain adaptation~\cite{garg2023rlsbench,popordanoska2024lascal} and extended to priors that change over time~\cite{wu2021online} or to one unknown class~\cite{garg2022osls}. Except for plain EM, they need a labelled source hold-out, and all of them assume a source-trained classifier. Long-tailed recognition~\cite{zhang2023longtail} learns from skewed training data, and its test-agnostic form~\cite{wei2024lsc} corrects an unknown test prior but does not detect absent classes. Zero-shot VLM predictions carry a label bias of their own, which can be removed with labelled data~\cite{zhu2023gla}, a given label distribution~\cite{shin2024otter}, an online estimate of the prior~\cite{han2026lsa} or few effective classes per batch~\cite{zanella2025stata}. We have no labelled hold-out, start from an adapted classifier, and do not know the support of the target prior.

\subsection{Test-time correction}
Our correction leaves the model untouched, as does LAME~\cite{boudiaf2022lame}, which smooths predictions over neighbouring images. Other test-time methods~\cite{liang2025ttasurvey} deal with label shift in data streams~\cite{park2023lsa,jang2025dart}. Concurrent work~\cite{kim2026roar} shows that test-time refinement of a VLM can fall below zero-shot accuracy when classes are absent. None of these methods decides whether a class is absent. Of the remedies in \cref{tab:position}, only \Method{} tests for absent classes without source data, retraining or knowledge of the label set.

\begin{table}[t]
\centering\footnotesize\setlength{\tabcolsep}{2.4pt}
\caption{\textbf{Of these remedies, only \Method{} detects which classes are missing without source data or retraining.}\\ What each remedy needs and how it treats missing classes}
\label{tab:position}
\begin{threeparttable}
\begin{tabular*}{\columnwidth}{@{\extracolsep{\fill}}lcccc@{}}
\toprule
Remedy & Src-free & Post hoc & Knows & Existence \\
\midrule
SHOT, \mbox{CoWA-JMDS}$^\ast$~\cite{liang2020shot,lee2022cowa} & \cm & \xm & some miss & count cut \\
PADA, BA$^3$US~\cite{cao2018pada,liang2020ba3us} & \xm & \xm & nothing & \xm \\
GLC~\cite{qu2023glc} & \cm & \xm & nothing & weighted \\
DADA~\cite{wang2025dada} & \cm & \xm & nothing & count cut \\
VLM-guided~\cite{tang2024difo,tang2025prode,tang2026difopp} & \cm & \xm & nothing & \xm \\
BBSE, MLLS~\cite{lipton2018bbse,alexandari2020mlls} & \xm & \cm & nothing & \xm \\
LAME~\cite{boudiaf2022lame} & \cm & \cm & nothing & \xm \\
Oracle mask & \cm & \cm & which & given \\
\midrule
\textbf{\Method{} (ours)} & \cm & \cm & \textbf{nothing} & \textbf{tested} \\
\bottomrule
\end{tabular*}
\begin{tablenotes}[flushleft]\footnotesize\setlength{\labelsep}{0pt}\scriptspace=0pt
\item Src-free: no source data. Post hoc: no retraining. Knows: what must be known about the target label set. Existence: how absent classes are identified (count cut: classes with few assigned images are dropped; weighted: less weight, no decision). $^\ast$In their partial-set modes.
\end{tablenotes}
\end{threeparttable}
\end{table}

\section{Problem and Diagnosis}\label{sec:diagnosis}
\subsection{Setting}\label{sec:setting}
Let $\cY=\{1,\dots,K\}$ be the source label set and $\Delta_K$ the probability simplex over it. The target distribution $\PT$ of image--label pairs $(X,Y)$ has a class prior $\bm\pi\in\Delta_K$. We write $\cP=\{y:\pi_y>0\}$ for the present classes, $\KT=|\cP|$ for their number, and $\cA=\cY\setminus\cP$ for the absent classes. The target is \emph{complete} if $\cA=\emptyset$ and \emph{partial-set} otherwise. None of $\cP$, $\KT$ and $\bm\pi$ is known.

We are given $n$ unlabelled target images $x_1,\dots,x_n$ and two frozen classifiers. The first is a host with posterior $\bm q(x)\in\Delta_K$, obtained by any SFDA method; it predicts $\argmax_y q_y(x)$. The second is a VLM with zero-shot posterior $\bm c(x)\in\Delta_K$, computed from the class names. For a classifier $h$, let $R(h)=\PT(h(X)\neq Y)$ be its risk and $\Lambda(h)=\PT(h(X)\in\cA)$ its \emph{leakage}. A prediction in $\cA$ is always wrong, so $\Lambda(h)\le R(h)$. The task is to correct the predictions of the host using only $\{\bm q(x_i),\bm c(x_i)\}_{i=1}^n$.

\subsection{How much current methods leak}\label{sec:leak}
Three of our six hosts adapt the source network alone (SHOT, \mbox{CoWA-JMDS}, TPDS) and three are guided by CLIP (\mbox{ProDe-V}, DIFO, DIFO++); \cref{sec:protocol} describes the protocol. They send 11--39\% of their predictions to absent classes on Office-Home, 18--53\% on \mbox{DomainNet-126} and 18--44\% on \mbox{VisDA-C} (\cref{fig:motivation}(a)). For every host and benchmark, these errors are more than three times as frequent as confusions among the present classes. Restricting the outputs to the true label set would raise accuracy by 15.2, 17.0 and 16.9 points on average, many times the difference between recent methods.

A main cause lies in the training objective. SFDA methods typically minimise a loss of the form $\E[\phi(\bm q(X);X)]-\eta H(\bar{\bm q})$, where $\phi$ fits each image to a pseudo-label or a teacher, $\bar{\bm q}=\E[\bm q(X)]$ is the average prediction, $H$ is the entropy and $\eta>0$ weights the balance term~\cite{liang2020shot,ji2019iic}. The balance term stops self-training from collapsing onto a few classes~\cite{liang2020shot}, but it has a side effect.

\begin{proposition}[Balance terms keep mass on absent classes]\label{prop:balance}
Let the one-sided derivative of $\phi(\cdot\,;x)$ towards any vertex of $\Delta_K$ be at most $M$ ($M=1$ for cross-entropy and for the KL divergence to a teacher). At every point that is first-order stationary along the mixtures $\bm q\mapsto(1-\epsilon)\bm q+\epsilon\bm v_a$, where $\bm v_a$ is the vertex of class $a$, every class $a\in\cY$, absent ones included, satisfies
\begin{equation}\label{eq:floor}
\bar q_a\ \ge\ \exp\!\big(-H(\bar{\bm q})-M/\eta\big)\ \ge\ \tfrac1K\exp(-M/\eta) .
\end{equation}
\end{proposition}
Near zero the derivative of the entropy diverges, so no fitting loss with a bounded derivative can bring a class to zero mass. The entropy and mutual-information terms of some hosts can be treated similarly under further conditions (Supplement~\ref{sec:proofs}). The floor concerns the average prediction, not the number of images assigned to a class. A trained network only approximates such a point, and many absent classes end below the floor, but the balance term has the predicted effect. When it is removed from DIFO on Office-Home, the average prediction for the median absent class falls from 13.7 to 1.4\% of the uniform share $1/K$, and the leakage from 11.7 to 4.9\% (from 19.2 to 12.7\% on \mbox{DomainNet-126}). The remaining leakage has other sources, such as a source model trained on all $K$ classes. \mbox{CoWA-JMDS}, for instance, leaks without an explicit balance term.

\subsection{Why class frequency is not enough}\label{sec:counting}
Removing the leak without labels means turning the outputs of the host into a set of classes. On Office-Home, class frequencies are enough for this. Estimated from DIFO, they rank present above absent classes almost perfectly (area under the ROC curve, AUROC, 0.995), and a frequency cut works. \mbox{DomainNet-126} is long-tailed: its largest present class has 4 to 44 times as many images as its smallest. The AUROC of DIFO is still 0.965 there, yet the best frequency cut found on development data deletes 5.1 of the 40 present classes per task and keeps 5.9 absent ones (\cref{fig:motivation}(b) shows one task). The deleted classes are the rare ones. All their images are then misclassified, so per-class accuracy falls although overall accuracy rises. For the hosts without a VLM the ranking itself degrades (AUROC 0.86--0.93 on these two benchmarks), and the same cut keeps up to 71 of the 86 absent classes. \Cref{prop:balance} points to a cause: the balance term keeps mass on the absent classes, which can hide rare present ones. More target data do not lower this floor.

The unadapted VLM was never trained with a balance term. As a classifier it is weaker than the best adapted hosts. As a judge of existence it is close to the best host on Office-Home and better than every host on the other two benchmarks. The evidence score defined in \cref{sec:evidence} reaches an average AUROC of 0.992, 0.993 and 1.000, never less than 0.97 on any target (\cref{fig:motivation}(c)), and a single threshold deletes only 0.5 of 25, 0.3 of 40 and 0 of 6 present classes per task (\cref{tab:judge}; Supplement~\ref{sec:results} shows every class).

\section{Label-Shift Prior Correction}\label{sec:method}
\begin{figure*}[t]
\centering\begin{tikzpicture}[font=\footnotesize,>={Stealth[length=1.9mm]},
 box/.style={draw=black!45,rounded corners=1.5pt,align=center,inner sep=3pt,line width=.5pt},
 arr/.style={->,line width=.7pt,black!60}]
 \node[box,fill=black!4,text width=1.45cm,minimum height=1.05cm] (x) at (0,0) {Unlabelled\\target images};
 \node[box,fill=cO!10,text width=2.45cm,minimum height=.95cm] (v) at (2.75,.98) {\textbf{Unadapted VLM}\\zero-shot $\bm c(x)$};
 \node[box,fill=cB!10,text width=2.45cm,minimum height=.95cm] (h) at (2.75,-.98) {\textbf{Adapted host}\\any SFDA, $\bm q(x)$};
 \draw[arr] (x.east) -- ++(.32,0) |- (v.west); \draw[arr] (x.east) -- ++(.32,0) |- (h.west);
 \begin{scope}[shift={(4.75,.36)}]
  \draw[black!45,rounded corners=1.5pt,line width=.5pt] (0,0) rectangle (4.1,1.3);
  \node[anchor=north west,inner sep=2pt] at (.05,1.28) {\textbf{1\; Which classes exist?}};
  \foreach \i/\e/\c in {0/.62/cB,1/.58/cB,2/.64/cB,3/.09/cO,4/.55/cB,5/.05/cO,6/.6/cB,7/.03/cO,8/.12/cO,9/.5/cB}{\fill[\c] (.18+\i*.17,.12) rectangle ++(.115,\e);}
  \draw[densely dashed,line width=.6pt] (.1,.32) -- (1.98,.32) node[right,inner sep=1.5pt,font=\scriptsize] {$\theta$};
  \node[anchor=west,align=left,inner sep=0pt,font=\scriptsize] at (2.33,.52) {evidence test:\\keep if $\hat e_y\ge\theta$};
 \end{scope}
 \draw[arr] (v.east) -- (4.75,.98);
 \begin{scope}[shift={(4.75,-1.66)}]
  \draw[black!45,rounded corners=1.5pt,line width=.5pt] (0,0) rectangle (4.1,1.3);
  \node[anchor=north west,inner sep=2pt] at (.05,1.28) {\textbf{2\; How frequent are they?}};
  \foreach \i/\e/\c in {0/.62/cB,1/.4/cB,2/.27/cB,4/.17/cB,6/.12/cB,9/.07/cB}{\fill[\c] (.18+\i*.17,.12) rectangle ++(.115,\e);}
  \foreach \i in {3,5,7,8}{\node[font=\tiny,text=cO,inner sep=0pt] at (.2375+\i*.17,.19) {$\times$};}
  \node[anchor=west,align=left,inner sep=0pt,font=\scriptsize] at (2.33,.52) {EM on $\Sh$ gives\\the prior $\hat{\bm\pi}$};
 \end{scope}
 \draw[arr] (h.east) -- (4.75,-.98);
 \draw[arr] (6.8,.36) -- (6.8,-.36) node[midway,right,font=\scriptsize,inner sep=2pt] {$\Sh$};
 \node[box,fill=white,text width=2.75cm,minimum height=.95cm] (g) at (10.6,.98) {\textbf{Enough missing?}\\[1pt]$1-|\Sh|/K\ge g$};
 \draw[arr] (8.85,.98) -- (g.west);
 \node[box,fill=black!4,text width=2.75cm,minimum height=.95cm] (r) at (10.6,-.98) {\textbf{3\; Re-label}\\[1pt]$\argmax_{y\in\Sh}\hat\pi_y\,q_y(x)$};
 \draw[arr] (8.85,-.98) -- (r.west);
 \draw[arr] (g.south) -- (r.north) node[midway,right,font=\scriptsize,inner sep=2pt] {yes};
 \node[box,fill=black!4,text width=2.05cm,minimum height=.95cm] (o1) at (14.35,.98) {host prediction\\unchanged};
 \node[box,fill=black!4,text width=2.05cm,minimum height=.95cm] (o2) at (14.35,-.98) {corrected\\prediction};
 \draw[arr] (g.east) -- (o1.west) node[midway,above,font=\scriptsize,inner sep=2pt] {no};
 \draw[arr] (r.east) -- (o2.west);
 \node[font=\scriptsize] at (14.35,.02) {\textcolor{cB}{$\blacksquare$} present\quad\textcolor{cO}{$\blacksquare$} absent};
\end{tikzpicture}

\caption{\textbf{Overview of \Method{}.} The unadapted VLM decides which classes exist (step 1), the adapted host decides how frequent they are (step 2), and Bayes' rule re-labels the images (step 3). If fewer than a third of the classes fail the test, the target is treated as complete and the host's predictions are returned unchanged. Nothing is trained.}
\label{fig:overview}
\end{figure*}
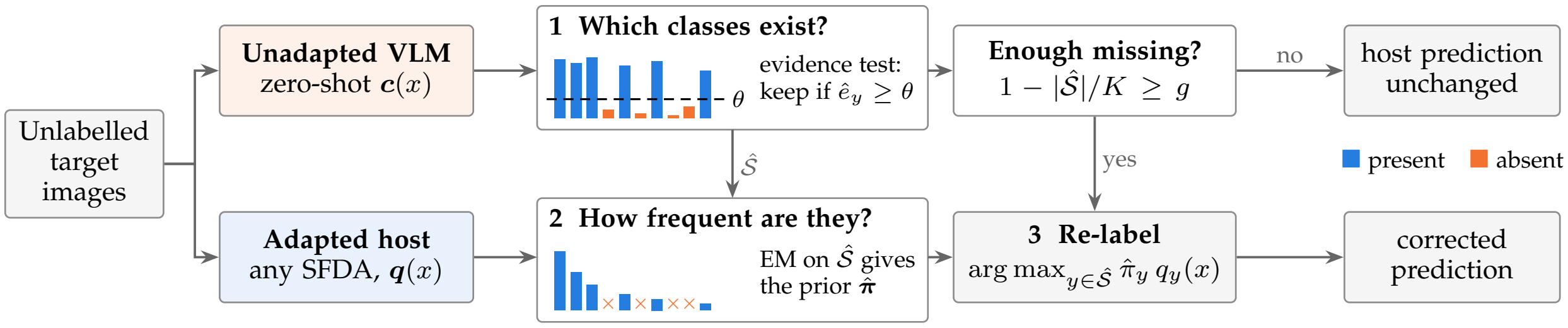

\Method{} first asks the unadapted VLM which of the $K$ classes have convincing images in the target. If nearly all of them do, it keeps the predictions of the host. Otherwise it uses the posteriors of the host to estimate how frequent the remaining classes are, and re-labels every image under the estimated prior (\cref{fig:overview,alg:lspc}).

\subsection{Which classes exist: the evidence test}\label{sec:evidence}
The number of images that a classifier assigns to a class does not distinguish a rare class from an absent one. We therefore measure how confident the VLM is on the images that claim the class. For a class prior $\bm\rho$, let
\begin{equation}\label{eq:resp}
r_y(x)=\frac{\rho_y\,c_y(x)}{\sum_{k}\rho_k\,c_k(x)}
\end{equation}
be the responsibility of class $y$ for image $x$ under the VLM. The \emph{evidence} for class $y$ is its responsibility-weighted average responsibility,
\begin{equation}\label{eq:evidence}
\hat e_y=\frac{\sum_{i}r_y(x_i)^2}{\sum_{i}r_y(x_i)}\in[0,1].
\end{equation}
This is the diagonal of the normalised class-confusion matrix of MCC~\cite{jin2020mcc} with equal sample weights. MCC is a training loss, whereas we threshold the diagonal on the outputs of a frozen VLM. If images are drawn in proportion to their claim on class $y$, then $\hat e_y$ is the average probability that the VLM gives to that claim. In \cref{fig:teaser}, ten clear images of a tapir give evidence near 1. A thousand images that each might show one with probability 0.05 carry more mass, but their evidence is only 0.05. We set $\bm\rho$ to the maximum-likelihood prior of the VLM, computed by EM as in \cref{sec:em}, and declare as existing the classes
\begin{equation}\label{eq:support}
\Sh=\{y:\hat e_y\ge\theta\},\qquad\theta=0.2 .
\end{equation}

The next theorem shows what the evidence of a class depends on. Let $m_y=\E[r_y(X)]$ be the mass that claims class $y$ and $e_y=\E[r_y(X)^2]/m_y$ its population evidence.

\begin{theorem}[Reliability of the evidence test]\label{thm:support}
Let $\bm\rho$ be fixed, let the $x_i$ be i.i.d.\ from $\PT$, and set $e_y=\hat e_y=0$ where the denominator is zero.
(a) For a present class $y$ with $m_y>0$, let $a_y=\E[r_y(X)\mid Y=y]$ and let $\nu_y=\sum_{k\neq y}\pi_k\E[r_y(X)\mid Y=k]$ be the mass that it receives from other classes. Then
$e_y\ge a_y\cdot\pi_ya_y/(\pi_ya_y+\nu_y)$.
(b) For an absent class $y$, $e_y\le\sup_x r_y(x)$.
(c) Let $\delta\in(0,1)$ and $\ell=\log(3K/\delta)$. With probability at least $1-\delta$, all classes with $n\,m_y\ge10\,\ell$ satisfy
\begin{equation}\label{eq:conc}
|\hat e_y-e_y|\le3\sqrt{\ell/(n\,m_y)} .
\end{equation}
(d) With probability at least $1-\delta$, all classes with $e_y\neq\theta$ and $n\,m_y\ge9\,\ell/(e_y-\theta)^2$ satisfy $y\in\Sh$ if and only if $e_y>\theta$.
\end{theorem}
By part (a), a present class has high evidence if the VLM is confident on its images and other classes add little mass. In this bound, and for a fixed $\bm\rho$, its frequency enters only through the contamination ratio $\nu_y/\pi_y$. By part (c), the sampling error depends on $n\,m_y$, the expected total responsibility for the class, roughly the \emph{number} of images that claim it. At equal $n\,m_y$, rare and common classes have the same bound. Part (d) gives the guarantee: once enough images claim a class, the test keeps it exactly when its population evidence exceeds $\theta$. More images reduce the sampling error, but not the errors of the VLM: on each of our ten targets, 1 to 14 absent classes have evidence above $\theta$. The constants are conservative, and about 20 images per class were enough in our tests (\cref{sec:analysis}).

\emph{Proof sketch.} (a) keeps only the images of class $y$ in the numerator and applies Jensen's inequality. (b) holds because $e_y$ is a weighted average of $r_y$. For (c), the error $\hat e_y-e_y$ is the average of $r_y(r_y-e_y)$, which has mean zero, divided by the average of $r_y$. Both variances are at most $m_y$, so Bernstein's inequality controls both averages, and a union bound covers the classes. Part (d) compares this error with the distance of $e_y$ from $\theta$. Supplement~\ref{sec:proofs} gives the details.

The theorem takes $\bm\rho$ as fixed, whereas we estimate it from the same images, so it does not cover the full algorithm. We therefore split each target at random 20 times and took $\bm\rho$ from one half and the evidence from the other. On average, 98\% of the class decisions agree with those on the full target (92\% at worst), and the gate never changes.

\subsection{Whether any class is missing: the gate}\label{sec:gate}
On a complete target the predictions of the host should be kept, and the same test can tell us when this is the case. We correct only if a substantial share of the classes fails it,
\begin{equation}\label{eq:gate}
1-|\Sh|/K\ \ge\ g,\qquad g=1/3,
\end{equation}
and return the predictions of the host otherwise, or if no class passes the test. A long tail does not by itself raise the share of flagged classes, as long as every class has enough images. Criteria based on the entropy of the estimated prior lack this property and mistake a long tail for missing classes (\cref{sec:complete}).

\subsection{How frequent they are: prior estimation}\label{sec:em}
With the support fixed, the posteriors of the host supply the frequencies. As a modelling choice, we take the uniform distribution as the reference prior of the host. For a prior $\bm\rho$ supported on $\Sh$, the average log-likelihood of the target is, up to a constant,
\begin{equation}\label{eq:mle}
L_n(\bm\rho)=\frac1n\sum_{i=1}^n\log\sum_{y\in\Sh}\rho_y\,q_y(x_i),\qquad\bm\rho\in\Delta_{\Sh},
\end{equation}
where $\Delta_{\Sh}$ is the face of the simplex on $\Sh$. We take a maximiser $\hat{\bm\pi}$ of $L_n$ as the estimate. EM~\cite{dempster1977em,saerens2002adjusting} starts from the uniform prior on $\Sh$ and iterates
\begin{equation}\label{eq:em}
\rho_y\leftarrow\rho_y\,w_y(\bm\rho),\qquad w_y(\bm\rho)=\frac1n\sum_{i=1}^n\frac{q_y(x_i)}{\sum_{k\in\Sh}\rho_kq_k(x_i)} .
\end{equation}
We write $\Keff(\bm\rho)=\exp H(\bm\rho)$ for the effective number of classes of a prior. The iteration finds the best prior on the support.

\begin{theorem}[Prior estimation on the support]\label{thm:em}
Let $q_y(x_i)>0$ for all $i$ and $y$. (a) $L_n$ is concave on $\Delta_{\Sh}$. (b) $\hat{\bm\pi}$ is a maximiser if and only if $w_y(\hat{\bm\pi})\le1$ for all $y\in\Sh$, with equality where $\hat\pi_y>0$. (c) Every step \cref{eq:em} increases $L_n$ unless $\bm\rho$ is a fixed point. (d) After $T$ steps from the uniform prior,
\begin{equation}\label{eq:rate}
L_n(\hat{\bm\pi})-L_n(\bm\rho^{(T)})\ \le\ \frac{1}{T}\log\frac{|\Sh|}{\Keff(\hat{\bm\pi})} .
\end{equation}
\end{theorem}

\begin{corollary}[Partial domain adaptation takes one step]\label{cor:pada}
For $\Sh=\cY$ the first iterate is $\rho^{(1)}_y=\frac1n\sum_iq_y(x_i)$. Up to scale, these are the class weights of PADA~\cite{cao2018pada} and BA$^3$US~\cite{liang2020ba3us}.
\end{corollary}
The problem therefore has no spurious local optimum, and the gap closes at rate $1/T$ with a constant that vanishes when the prior is uniform on the support. Classes that pass the test by mistake are not forced to receive mass: by (b), the maximiser has $\hat\pi_y=0$ wherever $w_y<1$. For (d), the gap before each step is at most the difference of two KL divergences, and the sum over the steps telescopes (Supplement~\ref{sec:proofs}). By \cref{cor:pada}, the class weights of partial domain adaptation are the first iterate of this estimator, and \cref{sec:compare} measures what the remaining iterations add.

\subsection{Re-labelling and its risk}\label{sec:risk}
The corrected prediction is
\begin{equation}\label{eq:rule}
\hat y(x)=h_{\hat{\bm\pi}}(x),\qquad h_{\bm\rho}(x)=\argmax_{y}\ \rho_y\,q_y(x).
\end{equation}
We justify it with the usual label-shift argument, applied to the \emph{adapted} model.

\begin{assumption}[Prior-shift calibration]\label{ass:calib}
There are densities $p_1,\dots,p_K$, where $p_y$ is the target class-conditional density for $y\in\cP$, with $q_y(x)=p_y(x)/\sum_kp_k(x)$ for $\PT$-almost every $x$.
\end{assumption}
Under this assumption, the host is the Bayes classifier of a hypothetical target in which all $K$ classes are equally frequent. The rest of the shift from source to target is left to the adaptation. This is an idealisation~\cite{guo2017calibration}. When we run EM on all $K$ classes, some mass remains on absent ones, so we test existence separately.

\begin{theorem}[Excess risk]\label{thm:risk}
Under \cref{ass:calib}, $h_{\bm\pi}$ is Bayes-optimal with $\Lambda(h_{\bm\pi})=0$, and for every $\bm\rho\in\Delta_K$
\begin{equation}\label{eq:risk}
R(h_{\bm\rho})-R(h_{\bm\pi})\ \le\ \|\bm\rho-\bm\pi\|_1 .
\end{equation}
In particular, if $\bm\rho$ is supported on $\Sh$, the right-hand side is $\sum_{y\in\cP\cap\Sh}|\rho_y-\pi_y|+\bm\rho(\Sh\setminus\cP)+\bm\pi(\cP\setminus\Sh)$.
\end{theorem}
The three terms are the errors in frequency, the mass left on absent classes, and the mass of present classes that were deleted. The host itself corresponds to the uniform prior, whose error is $2(1-\KT/K)$ when the present classes are balanced, so the bound leaves more room for improvement the more classes are missing. Supplement~\ref{sec:proofs} gives the proof.

\begin{proposition}[Frequency errors are limited by the margin, existence errors are not]\label{prop:softhard}
Let $\mu(x)$ be the difference between the two largest logits of the host and let $\bm\rho$ be a prior on $\Sh$. (a) If $\rho_j>0$, reweighting by $\bm\rho$ changes a host prediction $j$ only at images with $\mu(x)\le\log(\max_k\rho_k/\rho_j)$. (b) If $j\in\cP\setminus\Sh$, every image of class $j$ is misclassified.
\end{proposition}
A class whose estimated frequency is a tenth of the largest one can lose only predictions with a margin of up to 2.3, although these may be all its predictions. A deleted class loses all its images and, in per-class accuracy, up to $1/\KT$, which is why \Method{} uses its second model for existence.

\begin{algorithm}[t]
\caption{\Method{} (post hoc, source-free, training-free)}\label{alg:lspc}
\footnotesize
\begin{algorithmic}[1]
\REQUIRE host posteriors $\bm q(x_i)$, VLM zero-shot posteriors $\bm c(x_i)$, $i\le n$; $\theta=0.2$, $g=1/3$
\STATE $\bm\rho\leftarrow$ EM prior of $\bm c$ on all $K$ classes \hfill\cref{eq:em} with $\bm c$ for $\bm q$
\STATE $\hat e_y\leftarrow\sum_ir_y(x_i)^2/\sum_ir_y(x_i)$;\ \ $\Sh\leftarrow\{y:\hat e_y\ge\theta\}$ \hfill\cref{eq:resp,eq:evidence,eq:support}
\IF{$1-|\Sh|/K<g$ \OR $\Sh=\emptyset$} \RETURN $\argmax_yq_y(x_i)$ \hfill gate \cref{eq:gate} \ENDIF
\STATE $\hat{\bm\pi}\leftarrow$ EM prior of $\bm q$ on $\Sh$ \hfill\cref{eq:em}
\RETURN $\argmax_{y\in\Sh}\hat\pi_y\,q_y(x_i)$ \hfill\cref{eq:rule}
\end{algorithmic}
\end{algorithm}

\subsection{Variants and cost}\label{sec:variants}
We consider three variants. \textbf{\mbox{\Method{}-U}} replaces $\hat{\bm\pi}$ by the uniform prior on $\Sh$ and targets the per-class mean, for which every present class counts equally. \textbf{\mbox{\Method{}-V}} takes the frequencies from the VLM as well, by EM on $\bm c$ over $\Sh$. \textbf{\mbox{\Method{}-H}} needs no VLM and takes both answers from the host: EM on all $K$ classes, a cut that keeps $\{y:\hat\pi_y\ge0.2/\Keff(\hat{\bm\pi})\}$, and a gate that corrects only if $\Keff(\hat{\bm\pi})/K\le0.75$. It can stand in when no suitable VLM is available.

The correction applies to any posterior. Where the VLM may also vote on the label, we \emph{pool} the two models and use $\bm q\oplus\bm c$, the normalised $\sqrt{q_yc_y}$, in place of $\bm q$ in steps 2 and 3.

The evidence depends on the target only, so we compute it once for all hosts. EM runs until no entry changes by more than $10^{-7}$ (at most 200 steps). Without the forward pass of the VLM, the correction takes a median of 3\,ms per target on Office-Home, 91\,ms on \mbox{DomainNet-126} and 25\,ms on \mbox{VisDA-C}, on a two-core CPU. That pass is needed once per image, and VLM-guided hosts have already made it.

\section{Experiments}\label{sec:experiments}

\subsection{Protocol}\label{sec:protocol}
\textbf{Benchmarks.} \emph{Office-Home}~\cite{venkateswara2017officehome} has 65 classes in four domains (Art, Clipart, Product, Real World). We follow the standard partial-set protocol, in which the target keeps the first 25 classes in alphabetical order (12 tasks)~\cite{cao2018pada,liang2020shot}. \emph{\mbox{VisDA-C}}~\cite{peng2018visda} has 12 classes, of which the first 6 are kept, in both directions between synthetic and real images~\cite{liang2022shotpp}. No partial-set protocol exists for \emph{\mbox{DomainNet-126}}~\cite{peng2019domainnet}, so we keep the first 40 of its 126 classes on the 7 tasks of AdaContrast~\cite{chen2022adacontrast}. It is the hardest of the three benchmarks, because two thirds of the classes are absent and the present ones are long-tailed. We report overall accuracy and, where classes are imbalanced, the per-class mean over present classes, which is the standard metric for \mbox{VisDA-C}.

\textbf{Hosts.} We run SHOT~\cite{liang2020shot}, \mbox{CoWA-JMDS}~\cite{lee2022cowa}, TPDS~\cite{tang2024tpds}, \mbox{ProDe-V}~\cite{tang2025prode}, DIFO~\cite{tang2024difo} and DIFO++~\cite{tang2026difopp} with their public code and default settings, including the balance term where there is one. \mbox{ProDe-V} ran without one on \mbox{DomainNet-126} (Supplement~\ref{sec:s-hosts}). We change only the list of target images and the backbone on \mbox{VisDA-C}, so that all hosts use a \mbox{ResNet-50}~\cite{he2016resnet}. The VLM is CLIP \mbox{ViT-B/32} with the prompt ``a photo of a [class].'', which already guides the last three hosts. For the first three it is an additional model, and \cref{sec:vlm} separates its contribution.

\textbf{Constants.} We set $\theta$ and $g$ on development targets of a single host, DIFO on Office-Home. These are 30 partial-set targets with random sets of 10 to 40 classes from the same domains, and the 12 complete targets. The gain is flat for $\theta\in[0.05,0.25]$, and we take $\theta=0.2$. The share of flagged classes is at most 0.29 on the complete and at least 0.37 on the partial-set development targets, and $g$ is the midpoint. Both values are used throughout.

We chose the VLM as the judge of existence using results on these same benchmarks. \mbox{CoWA-JMDS} and TPDS on \mbox{DomainNet-126} and \mbox{VisDA-C} were held out from this selection, and \Method{} improves all 18 of these host--task pairs, by 8.1 to 31.4 points.

\subsection{Main results}\label{sec:main}
\begin{table*}[t]
\centering\footnotesize\setlength{\tabcolsep}{2.4pt}
\caption{\textbf{\Method{} improves all six SFDA methods on all 21 partial-set tasks, by 9.5 to 12.9 points on average.}\\ Accuracy (\%) before and after correction on three benchmarks}
\label{tab:main}\renewcommand{\arraystretch}{1.00}
\begin{threeparttable}
\begin{tabular*}{\textwidth}{@{\extracolsep{\fill}}l ccl@{\hspace{6pt}} ccl@{\hspace{6pt}} ccl@{\hspace{6pt}} ccl@{\hspace{6pt}} cc@{}}
\toprule
& \multicolumn{3}{c}{Office-Home} & \multicolumn{3}{c}{\mbox{DomainNet-126}} & \multicolumn{3}{c}{\mbox{DomainNet-126}, per class} & \multicolumn{3}{c}{\mbox{VisDA-C}, per class} & \multicolumn{2}{c}{Improved (of 21)} \\
\cmidrule(lr){2-4}\cmidrule(lr){5-7}\cmidrule(lr){8-10}\cmidrule(lr){11-13}\cmidrule(l){14-15}
Host & Host & \mbox{\Method{}-H} & \multicolumn{1}{c}{\Method{}} & Host & \mbox{\Method{}-H} & \multicolumn{1}{c}{\Method{}} & Host & \mbox{\Method{}-H} & \multicolumn{1}{c}{\Method{}} & Host & \mbox{\Method{}-H} & \multicolumn{1}{c}{\Method{}} & \mbox{\Method{}-H} & \Method{} \\
\midrule
SHOT & 59.9 & \phantom{+}60.8 & \textbf{75.2}\,\gain{+15.3} & 52.2 & \phantom{+}56.9 & \textbf{70.9}\,\gain{+18.7} & 55.4 & \phantom{+}58.0 & \textbf{70.4}\,\gain{+15.1} & 56.3 & \phantom{+}56.3 & \textbf{67.7}\,\gain{+11.4} & 14 & \textbf{21} \\
\mbox{CoWA-JMDS} & 59.3 & \phantom{+}61.6 & \textbf{73.2}\,\gain{+13.9} & 54.2 & \phantom{+}60.6 & \textbf{68.6}\,\gain{+14.3} & 55.2 & \phantom{+}57.2 & \textbf{65.8}\,\gain{+10.5} & 55.0 & \phantom{+}55.0 & \textbf{67.5}\,\gain{+12.5} & 15 & \textbf{21} \\
TPDS & 56.9 & \phantom{+}57.1 & \textbf{75.5}\,\gain{+18.6} & 41.9 & \phantom{+}43.6 & \textbf{66.2}\,\gain{+24.3} & 46.8 & \phantom{+}48.3 & \textbf{67.7}\,\gain{+20.9} & 73.5 & \phantom{+}73.5 & \textbf{79.8}\,\gain{\phantom{0}+6.3} & \phantom{0}5 & \textbf{21} \\
\mbox{ProDe-V} & 71.9 & \phantom{+}83.5 & \textbf{86.1}\,\gain{+14.2} & 77.5 & \phantom{+}80.6 & \textbf{84.3}\,\gain{\phantom{0}+6.9} & 77.8 & \phantom{+}78.6 & \textbf{83.5}\,\gain{\phantom{0}+5.7} & 65.9 & \phantom{+}66.0 & \textbf{79.7}\,\gain{+13.8} & 20 & \textbf{21} \\
DIFO & 84.9 & \phantom{+}\textbf{89.2} & 88.5\,\gain{\phantom{0}+3.6} & 75.0 & \phantom{+}79.6 & \textbf{81.9}\,\gain{\phantom{0}+7.0} & 73.0 & \phantom{+}72.3 & \textbf{77.8}\,\gain{\phantom{0}+4.7} & 82.2 & \phantom{+}83.3 & \textbf{89.3}\,\gain{\phantom{0}+7.0} & 20 & \textbf{21} \\
DIFO++ & 85.3 & \phantom{+}\textbf{89.8} & 89.3\,\gain{\phantom{0}+4.0} & 75.7 & \phantom{+}79.9 & \textbf{82.1}\,\gain{\phantom{0}+6.4} & 73.8 & \phantom{+}72.9 & \textbf{77.7}\,\gain{\phantom{0}+4.0} & 86.1 & \phantom{+}89.4 & \textbf{91.7}\,\gain{\phantom{0}+5.7} & 21 & \textbf{21} \\
\midrule
Mean gain & -- & \phantom{0}+4.0 & \llap{\textbf{+}}\textbf{11.6} & -- & \phantom{0}+4.1 & \llap{\textbf{+}}\textbf{12.9} & -- & \phantom{0}+0.9 & \llap{\textbf{+}}\textbf{10.1} & -- & \phantom{0}+0.7 & \phantom{0}\llap{\textbf{+}}\textbf{9.5} &  &  \\
\bottomrule
\end{tabular*}
\begin{tablenotes}[flushleft]\footnotesize\setlength{\labelsep}{0pt}\scriptspace=0pt
\item Host: SFDA method in its default settings. \mbox{\Method{}-H} (ours) corrects it without a second model; \Method{} (ours) lets the unadapted VLM test which classes exist. Small numbers: gain over the host; their 95\% bootstrap intervals extend at most 0.6 points to either side. Best of each group in bold. Improved: host--task pairs with higher overall accuracy.
\end{tablenotes}
\end{threeparttable}
\end{table*}

\begin{table*}[t]
\centering\footnotesize\setlength{\tabcolsep}{3.6pt}
\caption{\textbf{With \Method{}, DIFO and DIFO++ exceed the published Office-Home results with the same VLM, even those of informed methods.}\\ Accuracy (\%) on the 12 partial-set tasks (25 of 65 classes present, \mbox{ResNet-50})}
\label{tab:oh}\renewcommand{\arraystretch}{1.03}
\begin{threeparttable}
\begin{tabular*}{\textwidth}{@{\extracolsep{\fill}}l cccccccccccc cc@{}}
\toprule
Method & A$\to$C & A$\to$P & A$\to$R & C$\to$A & C$\to$P & C$\to$R & P$\to$A & P$\to$C & P$\to$R & R$\to$A & R$\to$C & R$\to$P & Mean & $\Lambda$ \\
\midrule
\multicolumn{15}{@{}l}{\emph{Published results}} \\
SHOT$^\dagger$~\cite{liang2020shot} & 64.8 & 85.2 & 92.7 & 76.3 & 77.6 & 88.8 & 79.7 & 64.3 & 89.5 & 80.6 & 66.4 & 85.8 & 79.3 & n/r \\
\mbox{CoWA-JMDS}$^\dagger$~\cite{lee2022cowa} & 69.6 & 93.2 & 92.3 & 78.9 & 81.3 & 92.1 & 79.8 & 71.7 & 90.0 & 83.8 & 72.2 & 93.7 & 83.2 & n/r \\
\mbox{ProDe-V}~\cite{tang2025prode} & 70.2 & 89.7 & 90.4 & 84.1 & 90.7 & 91.4 & 85.5 & 69.9 & 92.9 & 87.8 & 68.5 & 89.7 & 84.2 & n/r \\
DIFO~\cite{tang2024difo} & 70.2 & 91.7 & 91.5 & 87.8 & 92.6 & 92.9 & 87.3 & 70.7 & 92.9 & 88.5 & 69.6 & 91.5 & 85.6 & n/r \\
CausalDA~\cite{tang2026causalda} & -- & -- & -- & -- & -- & -- & -- & -- & -- & -- & -- & -- & 87.1 & n/r \\
DIFO++~\cite{tang2026difopp} & 75.9 & 90.2 & 90.9 & 88.4 & 91.8 & 92.5 & 87.5 & 75.6 & 93.3 & 89.5 & 74.3 & 90.8 & 86.7 & n/r \\
ViLAaD++$^\dagger$~\cite{tarashima2025vilaad} & 75.7 & 93.9 & 93.7 & 88.9 & 92.7 & 93.2 & 88.8 & 76.9 & 94.1 & 90.9 & 76.8 & 93.3 & 88.2 & n/r \\
LFM$^\ddagger$~\cite{li2026lfm} & 80.9 & 91.7 & 94.4 & 89.6 & 92.3 & 94.9 & 89.4 & 80.8 & 94.4 & 90.1 & 80.5 & 92.3 & 89.3 & n/r \\
\midrule
\multicolumn{15}{@{}l}{\emph{Our runs, default settings (the method is not told that classes are missing)}} \\
SHOT & 50.3 & 66.3 & 71.9 & 56.5 & 59.6 & 66.3 & 58.9 & 48.2 & 66.9 & 63.6 & 44.5 & 65.5 & 59.9 & 35.0 \\
\mbox{CoWA-JMDS} & 47.6 & 68.1 & 74.1 & 54.5 & 59.8 & 64.0 & 55.2 & 44.2 & 64.9 & 61.6 & 47.1 & 70.5 & 59.3 & 34.2 \\
TPDS & 50.4 & 64.2 & 63.7 & 55.6 & 59.3 & 61.7 & 57.5 & 46.9 & 60.5 & 56.5 & 45.0 & 61.2 & 56.9 & 39.0 \\
\mbox{ProDe-V} & 67.2 & 73.6 & 77.6 & 70.2 & 72.4 & 76.5 & 71.6 & 67.5 & 75.1 & 71.0 & 68.2 & 72.3 & 71.9 & 24.8 \\
DIFO & 76.4 & 87.2 & 90.9 & 83.4 & 88.0 & 91.3 & 83.1 & 77.1 & 91.8 & 82.4 & 76.6 & 90.2 & 84.9 & 11.7 \\
DIFO++ & 76.1 & 88.2 & 91.3 & 86.0 & 87.2 & 91.7 & 85.0 & 76.5 & 91.9 & 85.2 & 74.7 & 89.6 & 85.3 & 11.3 \\
DIFO++ $\oplus$ VLM & 78.1 & 91.7 & 92.8 & 87.1 & 91.0 & 93.6 & 87.2 & 78.1 & 93.5 & 87.2 & 77.2 & 91.3 & 87.4 & \phantom{0}8.9 \\
\midrule
\multicolumn{15}{@{}l}{\emph{The same runs with \Method{} (ours)}} \\
SHOT + \Method{} (ours) & 59.4 & 80.1 & 87.7 & 73.4 & 79.3 & 83.9 & 76.0 & 56.4 & 86.7 & 78.7 & 57.5 & 83.2 & 75.2 & \phantom{0}7.0 \\
\mbox{CoWA-JMDS} + \Method{} (ours) & 57.2 & 80.1 & 86.3 & 69.8 & 79.7 & 81.6 & 71.8 & 54.5 & 82.7 & 74.9 & 57.5 & 82.4 & 73.2 & \phantom{0}7.5 \\
TPDS + \Method{} (ours) & 60.1 & 81.6 & 86.7 & 74.3 & 80.4 & 83.1 & 77.0 & 57.2 & 86.1 & 78.3 & 58.9 & 81.8 & 75.5 & \phantom{0}8.5 \\
\mbox{ProDe-V} + \Method{} (ours) & 74.9 & 92.9 & 93.1 & 83.4 & 91.4 & 92.3 & 84.3 & 75.9 & 92.9 & 83.6 & 76.8 & 91.9 & 86.1 & \phantom{0}5.8 \\
DIFO + \Method{} (ours) & 76.7 & 92.9 & 95.1 & 88.5 & 93.3 & 95.3 & 88.8 & 77.5 & 95.2 & 88.2 & 77.1 & 93.4 & 88.5 & \phantom{0}4.1 \\
DIFO++ + \Method{} (ours) & 77.0 & 92.9 & 95.5 & 90.5 & 93.4 & 96.1 & 90.5 & 77.5 & 95.7 & 90.4 & 77.4 & 94.3 & 89.3 & \phantom{0}3.7 \\
DIFO++ $\oplus$ VLM + \Method{} (ours) & 79.0 & 94.2 & 95.9 & 91.2 & 94.2 & 96.6 & 91.6 & 79.2 & 96.4 & 91.4 & 79.0 & 94.0 & 90.2 & \phantom{0}3.4 \\
\bottomrule
\end{tabular*}
\begin{tablenotes}[flushleft]\footnotesize\setlength{\labelsep}{0pt}\scriptspace=0pt
\item Top: published results ($^\dagger$informed: told that classes are missing; $^\ddagger$larger VLM, CLIP ViT-B/16; CausalDA reports the mean only). Middle: our runs with public code. Bottom: the same runs corrected by \Method{}. $\Lambda$: leakage, the share of predictions on absent classes (\%, lower is better; n/r: not reported). $\oplus$\,VLM: pooled with zero-shot CLIP. A: Art, C: Clipart, P: Product, R: Real World.
\end{tablenotes}
\end{threeparttable}
\end{table*}

\Method{} improves the overall accuracy of all 126 host--task pairs and the per-class accuracy of 123 of them (\cref{tab:main}). The mean gains are +11.6 points on Office-Home, +12.9 on \mbox{DomainNet-126} and +11.5 on \mbox{VisDA-C} (+9.5 per class), and the smallest gain on a single pair is +0.2. Mean leakage falls from 26.0\% to 6.1\%, from 31.7\% to 8.6\% and from 32.4\% to 11.1\%. The host-only variant \mbox{\Method{}-H} does not lower the accuracy of any pair either, but it improves only 95 of them. For the hosts without a VLM it leaves 29 of 63 tasks unchanged, because their own posteriors look as if the target were complete. The correction also brings the hosts closer together. The gap between the best and the worst host shrinks from 28 to 16 points on Office-Home and from 36 to 18 on \mbox{DomainNet-126}. The correction thus removes close to half of the gap between the methods without changing their features.

Our runs of DIFO and DIFO++ on Office-Home are within 0.7 and 1.4 points of the published means in \cref{tab:oh}. Our \mbox{ProDe-V} run is 12.3 points below its published mean but reaches 84.8\% without its balance term (\cref{tab:told}), a setting that may explain the gap. \Method{} raises DIFO to 88.5\% and DIFO++ to 89.3\%, and pooling DIFO++ with the VLM raises this to 90.2\%. The best published result with the same VLM is the 88.2\% of ViLAaD++, which is told that classes are missing. Larger VLMs close or reverse the gap: LFM reaches 89.3\% with CLIP ViT-B/16, and ViLAaD++ reaches 93.4\% with ViT-L/14 at 336 pixels. The published SHOT and \mbox{CoWA-JMDS} were told as well. Without this information SHOT falls to 59.9\% in our runs, and \Method{} brings it back to 75.2\%. Knowing that classes are missing can thus matter more than the choice of the method, so a fair comparison needs equally informed methods.\looseness=1

On the other two benchmarks every host gains on every task (Supplement~\ref{sec:s-bytask}). On \mbox{DomainNet-126} the gain is +2.1 (DIFO++) to +31.4 points (TPDS), both on painting$\to$real. They leak 9.9 and 57.0\%, and the leakier host gains more.

\begin{figure*}[t]
\centering\includegraphics[width=\textwidth]{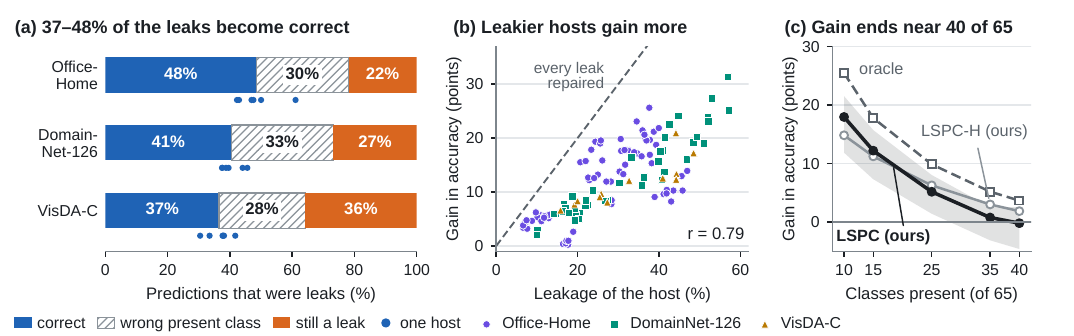}
\caption{\textbf{What the correction does and when it helps.} (a) What becomes of the predictions that were leaks, averaged over the six hosts. Dots: share that becomes correct for each host. (b) Gain of \Method{} against the leakage of the host for all 126 host--task pairs ($r$: Pearson correlation). On the dashed line the gain equals the leakage. (c) Gain of DIFO on Office-Home development targets with 10 to 40 of the 65 classes present, mean over six tasks. Band: range of \Method{} over the tasks. Oracle: the true label set with a uniform prior.}
\label{fig:when}
\end{figure*}

\textbf{What changes.} On average 48, 41 and 37\% of the leaked predictions (Office-Home, \mbox{DomainNet-126}, \mbox{VisDA-C}) become correct, 28 to 33\% move to a wrong present class, and 22 to 36\% remain on an absent class that passed the test (\cref{fig:when}(a)). Only 1.3, 1.0 and 0.3\% of the correct predictions become wrong. In the leaks that are repaired, the right class scores highest once the same probabilities are reweighted, as the label-shift view predicts.

\textbf{Reliability.} The 95\% bootstrap intervals of all 18 host--benchmark means (5{,}000 resamples of the images) exclude zero for both metrics, and the lowest bound is +3.3 points (DIFO on Office-Home). Three seeds of DIFO++ on Office-Home give +4.0, +3.8 and +4.2 points, and all 36 task--seed pairs improve (Supplement~\ref{sec:stats}).

\textbf{An exception.} For DIFO and DIFO++ on Office-Home, the host-only variant is 0.5 to 0.7 points better than \Method{} (\cref{tab:main}). The difference comes from the Clipart target, where the test deletes two of the 25 classes present. DIFO gains only 0.4 points there, against 4.7 on the other targets (\cref{sec:limits}).

\subsection{Long-tailed targets}\label{sec:longtail}
Overall accuracy can hide the loss of rare classes, so we also report the per-class mean on \mbox{DomainNet-126} (\cref{tab:main}). The frequency cut of \mbox{\Method{}-H} deletes 0.4 to 5.1 present classes per task. It raises the overall accuracy of DIFO and DIFO++ but lowers their per-class accuracy by 0.7 and 0.9 points. \Method{} deletes only 0.3 classes per task and raises per-class accuracy for every host, by 10.1 points on average. \mbox{\Method{}-U} favours rare classes further and reaches a mean per-class gain of +11.0, with 0.9 points less overall accuracy (\cref{tab:compare}).

To study the tail in isolation, we resample the Office-Home targets to an exponential class profile with a nominal ratio between the largest and the smallest class (\cref{fig:analysis}(d)). The per-class gain of \Method{} on DIFO and DIFO++ is +3.8 points at a ratio of 1 and +2.0 at 10. At a ratio of 50, where the rarest classes keep only one or two images, \Method{} lowers per-class accuracy by 3.3 points. The frequency cut falls much further over the same range, from +4.5 to $-22.5$, and already loses 7.8 points at a ratio of 20, where \Method{} still gains 1.1. By \cref{thm:support}, a class needs enough images.

\subsection{Comparison on identical outputs}\label{sec:compare}
\begin{table}[t]
\centering\footnotesize\setlength{\tabcolsep}{2.5pt}
\caption{\textbf{Testing which classes exist adds 7 to 9 points, and the choice of the prior at most 2.5.}\\ Mean gain (points) over the six hosts, same outputs for all}
\label{tab:compare}
\begin{threeparttable}
\begin{tabular*}{\columnwidth}{@{\extracolsep{\fill}}lccccc@{}}
\toprule
Correction & OH & DN & DN\textsubscript{pc} & Vi\textsubscript{pc} & Low. \\
\midrule
LAME~\cite{boudiaf2022lame} ($k=5$) & \phantom{0}+2.2 & \phantom{0}+4.6 & \phantom{0}+4.3 & \phantom{0}+0.3 & \phantom{0}3 \\
LAME, best $k$ ($k=40$) & \phantom{0}+8.5 & \phantom{0}+9.0 & \phantom{0}+4.4 & \phantom{0}+1.2 & \phantom{0}3 \\
One EM step (PADA~\cite{cao2018pada}) & \phantom{0}+2.2 & \phantom{0}+3.0 & \phantom{0}+2.0 & \phantom{0}+0.5 & \phantom{0}2 \\
EM on all $K$ classes~\cite{saerens2002adjusting} & \phantom{0}+3.1 & \phantom{0}+4.4 & \phantom{0}+3.0 & \phantom{0}+0.6 & \phantom{0}2 \\
\midrule
Support: host evidence & \phantom{0}+3.5 & \phantom{0}+4.0 & \phantom{0}\textminus{}1.5 & \phantom{0}\textminus{}2.8 & 10 \\
Support: pooled evidence & +10.0 & +13.2 & \phantom{0}+8.6 & \phantom{0}+5.3 & \phantom{0}2 \\
Support: VLM votes & +10.1 & \phantom{0}+8.3 & \phantom{0}+6.5 & \phantom{0}+7.9 & \phantom{0}0 \\
Support: VLM frequency & +12.0 & +12.4 & \phantom{0}+4.0 & \textbf{+12.2} & \phantom{0}5 \\
Oracle label set & +15.2 & +17.0 & +16.0 & +15.0 & \phantom{0}0 \\
\midrule
\mbox{\Method{}-H}, host only (ours) & \phantom{0}+4.0 & \phantom{0}+4.1 & \phantom{0}+0.9 & \phantom{0}+0.7 & \phantom{0}0 \\
\mbox{\Method{}-U}, uniform prior (ours) & +11.1 & +12.0 & \textbf{+11.0} & \phantom{0}+9.4 & \phantom{0}0 \\
\mbox{\Method{}-V}, VLM prior (ours) & \textbf{+12.2} & \textbf{+14.5} & \textbf{+11.0} & +11.3 & \phantom{0}0 \\
\Method{} (ours) & +11.6 & +12.9 & +10.1 & \phantom{0}+9.5 & \phantom{0}0 \\
\bottomrule
\end{tabular*}
\begin{tablenotes}[flushleft]\footnotesize\setlength{\labelsep}{0pt}\scriptspace=0pt
\item OH: Office-Home; DN: \mbox{DomainNet-126}; Vi: \mbox{VisDA-C}; pc: per-class mean. Low.: host--task pairs, of 126, whose accuracy falls. EM estimates the prior. Rows ``Support'': existing classes from another source, no gate, other steps as in \Method{}. Bold: best without the oracle.
\end{tablenotes}
\end{threeparttable}
\end{table}
\begin{table}[t]
\centering\footnotesize\setlength{\tabcolsep}{1.4pt}
\caption{\textbf{No test ranks classes better than the evidence of the unadapted VLM, which deletes at most 0.5 present classes per task.}\\ Six ways to decide which classes exist: AUROC and errors per task}
\label{tab:judge}
\begin{threeparttable}
\begin{tabular*}{\columnwidth}{@{\extracolsep{\fill}}l ccc ccc ccc@{}}
\toprule
& \multicolumn{3}{c}{Office-Home} & \multicolumn{3}{c}{\mbox{DomainNet-126}} & \multicolumn{3}{c}{\mbox{VisDA-C}} \\
\cmidrule(lr){2-4}\cmidrule(lr){5-7}\cmidrule(l){8-10}
Judge & AUC & Del. & Kept & AUC & Del. & Kept & AUC & Del. & Kept \\
\midrule
Host, frequency & .956 & 0.2 & 18.9 & .925 & 3.3 & 26.2 & \phantom{0}.856 & 0.1 & 4.1 \\
Host, evidence & .920 & 0.3 & 22.4 & .957 & 9.3 & 10.9 & \phantom{0}.868 & 0.6 & 4.8 \\
Pooled, evidence & .984 & 0.7 & \phantom{0}6.3 & .990 & 3.8 & \phantom{0}4.7 & \phantom{0}.947 & 0.1 & 3.5 \\
VLM, votes & .984 & 0.0 & \phantom{0}9.5 & .966 & 0.3 & 30.9 & \phantom{0}.986 & 0.0 & 2.5 \\
VLM, frequency & .988 & 1.8 & \phantom{0}1.2 & .978 & 6.0 & \phantom{0}3.6 & 1.000 & 0.0 & 0.5 \\
VLM, evidence (ours) & .992 & 0.5 & \phantom{0}4.0 & .993 & 0.3 & \phantom{0}9.6 & 1.000 & 0.0 & 1.5 \\
\bottomrule
\end{tabular*}
\begin{tablenotes}[flushleft]\footnotesize\setlength{\labelsep}{0pt}\scriptspace=0pt
\item Averages over six hosts. AUROC: ranking of present above absent classes (1 is perfect). Del.: present classes deleted. Kept: absent classes kept. Pooled: geometric mean of both posteriors. Present/absent classes: 25/40, 40/86 and 6/6.
\end{tablenotes}
\end{threeparttable}
\end{table}
We apply all corrections in \cref{tab:compare} to the same saved outputs, so that differences are due to the correction alone.

\textbf{Existing corrections.} LAME~\cite{boudiaf2022lame} smooths each prediction over its $k$ nearest neighbours. With $k=5$ it gains 0.3 to 4.6 points. If $k$ is tuned on the test labels, which favours LAME, the gain on Office-Home reaches +8.5, but this takes 40 neighbours. Such strong smoothing averages rare classes away and also harms complete targets: on Office-Home and \mbox{DomainNet-126} it costs 1.9 points on average and up to 7.4 on one task (Supplement~\ref{sec:lame}). Plain EM on all classes~\cite{saerens2002adjusting} improves on its own first step, the PADA weights, on every benchmark, as \cref{thm:em} suggests. It leaves most of the leak in place because it never decides that a class is absent.

\textbf{The judge of existence.} In the middle block of \cref{tab:compare} we keep steps 2 and 3 and take the support from another source; \cref{tab:judge} gives the corresponding errors. An evidence test on the posteriors of the host is worse than a cut on its frequencies, because hosts can be confident even when they leak. Pooling the two posteriors before the test matches the VLM alone in overall accuracy on \mbox{DomainNet-126}, but it deletes 3.8 present classes per task there and loses 1.6 points per class. A good ranking is not enough: on Office-Home the frequencies of the hosts reach an AUROC of 0.956, yet a cut on them keeps 19 of the 40 absent classes. If we keep classes by VLM \emph{votes}, 31 absent classes survive per task on \mbox{DomainNet-126}, and evidence is better by 1.5 to 4.6 points. A cut on the VLM \emph{frequencies} gains more than evidence on Office-Home and \mbox{VisDA-C}, but it can delete present classes. On \mbox{DomainNet-126} it deletes 6 of them per task and loses 6 points per class, and on the complete Clipart target it would open the gate and cost DIFO more than 22 points.

\textbf{The source of the frequencies.} Once the support is fixed, the prior of the host beats the uniform prior in overall accuracy, by 0.6 points on Office-Home and 0.9 on \mbox{DomainNet-126}, but not per class on the long-tailed benchmark. The host is not always the better source, however. For the three hosts without a VLM, the frequencies of the VLM (\mbox{\Method{}-V}) are better on all 63 tasks, by 2.0 points on average. For the three VLM-guided hosts the two are about equal (\mbox{\Method{}-V} is better on 31 of 63, by 0.2 points). We keep the frequencies of the host, which are better on the development targets, and report \mbox{\Method{}-V} as an ablation (Supplement~\ref{sec:s-vprior}). In total, \Method{} recovers 68 to 77\% of the overall gain of an oracle that knows the label set (63 to 72\% per class). Deciding which classes exist adds 7 to 9 points over EM on all classes, and the source of the prior at most 2.5.

\subsection{What the VLM contributes}\label{sec:vlm}
\begin{table}[t]
\centering\footnotesize\setlength{\tabcolsep}{3.4pt}
\caption{\textbf{Pooling host and VLM before the correction gives the best results, up to 90.2, 86.7 and 93.0\%.}\\ Accuracy (\%) of zero-shot CLIP, alone and pooled with each host}
\label{tab:vlm}\renewcommand{\arraystretch}{1.05}
\begin{threeparttable}
\begin{tabular*}{\columnwidth}{@{\extracolsep{\fill}}l cc cc cc@{}}
\toprule
& \multicolumn{2}{c}{Office-Home} & \multicolumn{2}{c}{\mbox{DomainNet-126}} & \multicolumn{2}{c}{\mbox{VisDA-C}} \\
\cmidrule(lr){2-3}\cmidrule(lr){4-5}\cmidrule(l){6-7}
Classifier & raw & +\Method{} & raw & +\Method{} & raw & +\Method{} \\
\midrule
VLM zero-shot alone & 81.6 & 83.7 & 76.3 & 82.5 & 86.4 & 90.9 \\
\midrule
SHOT $\oplus$ VLM & 68.3 & 84.3 & 69.0 & 83.8 & 61.4 & 77.4 \\
\mbox{CoWA-JMDS} $\oplus$ VLM & 72.9 & 84.6 & 74.2 & 83.9 & 76.4 & 88.5 \\
TPDS $\oplus$ VLM & 69.5 & 84.8 & 67.4 & 84.0 & 75.0 & 83.8 \\
\mbox{ProDe-V} $\oplus$ VLM & 80.8 & 87.5 & 78.8 & 86.2 & 74.0 & 85.5 \\
DIFO $\oplus$ VLM & 86.4 & 88.9 & 81.0 & 86.3 & 83.5 & 90.2 \\
DIFO++ $\oplus$ VLM & 87.4 & 90.2 & 81.6 & 86.7 & 87.5 & 93.0 \\
\bottomrule
\end{tabular*}
\begin{tablenotes}[flushleft]\footnotesize\setlength{\labelsep}{0pt}\scriptspace=0pt
\item \mbox{VisDA-C}: per-class mean. raw: before correction; +\Method{}: after it (ours). $\oplus$: normalised geometric mean of the two posteriors.
\end{tablenotes}
\end{threeparttable}
\end{table}
We also test the VLM as a classifier, alone and pooled with each host (\cref{tab:vlm}).

Zero-shot CLIP leaks as well, on 11.8, 18.7 and 13.2\% of the images, and \Method{} improves it by 2.1, 6.2 and 4.5 points when CLIP itself takes the place of the host. After this correction it is better than five of the six corrected hosts on \mbox{DomainNet-126} and on \mbox{VisDA-C}, and better than three of them on Office-Home. When the label set is unknown, adaptation in the default configuration therefore often adds little to the VLM. Much of the gain of SHOT, \mbox{CoWA-JMDS} and TPDS in \cref{tab:main} reflects access to a better-informed model, from which \Method{} takes only one bit per class.

The two models complement each other. Pooling alone does not remove the leakage, and \Method{} adds another 2.6 to 16.5 points. On Office-Home and \mbox{DomainNet-126}, pooling before the correction improves every host over \Method{} alone and over corrected CLIP. With DIFO++ it reaches 90.2\%, 86.7\% and 93.0\% on the three benchmarks, the best results in this paper. We recommend this configuration whenever the VLM may be used at test time.

\subsection{Complete targets, sensitivity and target size}\label{sec:analysis}\label{sec:complete}
\begin{figure*}[t]
\centering\includegraphics[width=\textwidth]{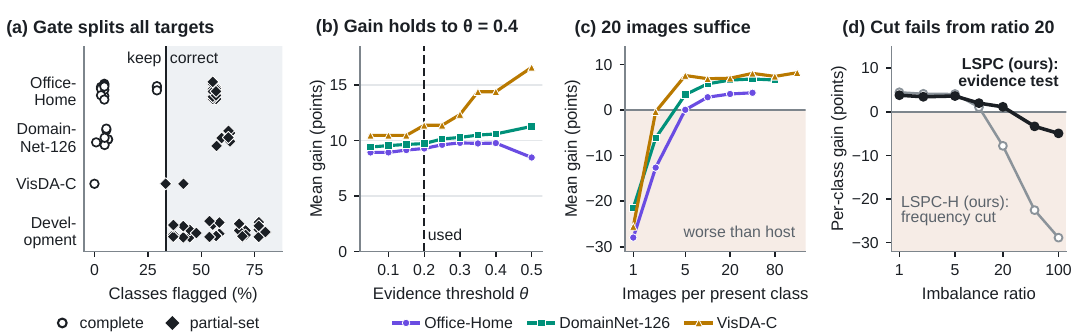}
\caption{\textbf{When the correction acts and how robust it is.} (a) Share of classes flagged as absent, one marker per target. The gate at one third (line) keeps the host on all complete targets and corrects all others. (b) Mean gain over four hosts (SHOT, \mbox{ProDe-V}, DIFO, DIFO++) against the evidence threshold, without the gate. (c) Mean gain of DIFO and DIFO++ when the evidence is computed on a random subset of the target, for sizes that every target offers. (d) Per-class gain of DIFO and DIFO++ on Office-Home, resampled to a nominal ratio of largest to smallest class (three draws).}
\label{fig:analysis}
\end{figure*}
\textbf{Complete targets.} The support depends only on the target and the VLM, so one test covers all hosts. The 20 tasks with complete targets share nine distinct targets. We used the 12 on Office-Home to set $g$, but not the 7 on \mbox{DomainNet-126} or the one on \mbox{VisDA-C}. At most 29\% of the classes are flagged (at most 6\% on \mbox{DomainNet-126}), which is below the gate, and every host is returned unchanged (\cref{fig:analysis}(a)). Without the gate, DIFO would lose 4.8 points on Office-Home and 1.1 on \mbox{DomainNet-126}. The long tail of \mbox{DomainNet-126} defeats the entropy-based gate of \mbox{\Method{}-H}, which opens on 2 of the 7 complete tasks and costs up to 2.6 points there. On partial-set targets the flagged share is 33 to 63\%. The margin is thin on one \mbox{VisDA-C} target, where 4 of 12 classes are flagged.

\textbf{Sensitivity.} The mean gain varies by less than one point for $\theta$ between 0.05 and 0.4 on Office-Home and by 1.2 points on \mbox{DomainNet-126} (\cref{fig:analysis}(b)). The value chosen on Office-Home is conservative elsewhere, and on \mbox{VisDA-C} $\theta=0.5$ would gain five points more. The gate is more sensitive. At $g=1/3$ it separates all complete from all partial-set targets only for $\theta$ from 0.2 to 0.25, because many Clipart classes fail the test and \mbox{VisDA-C} has only 12 (Supplement~\ref{sec:results}).

\textbf{Target size.} We compute the evidence on random subsets of the target (\cref{fig:analysis}(c)). The gain is negative with one or two images per present class, turns positive at five, and is within one point of its final value at 20, in line with \cref{thm:support}(c).

\textbf{When it helps.} The gain grows with the leakage. Over all 126 pairs the correlation is 0.79, and within a benchmark it is 0.68 to 0.94 (\cref{fig:when}(b)). For \mbox{\Method{}-H} the correlation is negative ($-0.34$), since it often leaves leaky hosts unchanged. The gain also depends on how many classes are present (\cref{fig:when}(c)). For DIFO it falls from +17.9 points with 10 present classes to +5.2 with 25, +0.8 with 35 and $-0.2$ with 40 of 65, in line with \cref{thm:risk}. When most classes are present, the two or three classes that the test loses cost as much as the correction gains, and \mbox{\Method{}-H} is the better choice.

\subsection{Estimating versus knowing}\label{sec:told}
\begin{table}[t]
\centering\footnotesize\setlength{\tabcolsep}{3.3pt}
\caption{\textbf{In 8 of 11 cases, a host corrected by \Method{} is more accurate than the same host retrained without its balance term.}\\ Accuracy (\%) with and without the balance term}
\label{tab:told}
\begin{threeparttable}
\begin{tabular*}{\columnwidth}{@{\extracolsep{\fill}}l ccc ccc ccc@{}}
\toprule
& \multicolumn{3}{c}{Office-Home} & \multicolumn{3}{c}{\mbox{DomainNet-126}} & \multicolumn{3}{c}{\mbox{VisDA-C}} \\
\cmidrule(lr){2-4}\cmidrule(lr){5-7}\cmidrule(l){8-10}
Host & On & Off & On+L & On & Off & On+L & On & Off & On+L \\
\midrule
SHOT & 59.9 & 70.4 & 75.2 & 52.2 & 65.9 & 70.9 & 56.3 & 68.6 & 67.7 \\
\mbox{ProDe-V} & 71.9 & 84.8 & 86.1 & -- & 77.5 & -- & 65.9 & 72.4 & 79.7 \\
DIFO & 84.9 & 89.0 & 88.5 & 75.0 & 79.2 & 81.9 & 82.2 & 87.6 & 89.3 \\
DIFO++ & 85.3 & 90.4 & 89.3 & 75.7 & 79.6 & 82.1 & 86.1 & 90.9 & 91.7 \\
\bottomrule
\end{tabular*}
\begin{tablenotes}[flushleft]\footnotesize\setlength{\labelsep}{0pt}\scriptspace=0pt
\item \mbox{VisDA-C}: per-class mean. On: default setting, not told. Off: told, so that the balance term is off. On+L: not told, corrected by \Method{} (ours). \mbox{ProDe-V} ran only without a balance term on \mbox{DomainNet-126}, where \Method{} lifts it to 84.3.
\end{tablenotes}
\end{threeparttable}
\end{table}
A user who knows that classes are missing can switch off the balance term and retrain the host. In 8 of 11 cases, the uninformed host with \Method{} is more accurate than the informed host without it (\cref{tab:told}). The exceptions are SHOT on \mbox{VisDA-C}, where the difference is within one point, and DIFO and DIFO++ on Office-Home, where \Method{} recovers 89\% and 79\% of the gain of knowing. Switching the term off also costs DIFO 1.2 and DIFO++ 0.9 points on complete Office-Home targets, on which \Method{} changes nothing. The two remedies can be combined. Informed hosts leak less, and \Method{} still improves ten of their eleven means, by 0.4 to 9.8 points; DIFO++ on Office-Home loses 0.3 points (Supplement~\ref{sec:results}).

\section{Discussion and Limitations}\label{sec:limits}
\textbf{Dependence on the VLM.} The test can lose a class of which the VLM recognises few images. On the Clipart target of Office-Home it deletes \emph{Clipboards} and \emph{Computer}, although CLIP labels 30 and 18\% of their images correctly. On the complete Clipart target it rejects 19 of 65 classes, just below the gate. Leaky hosts still gain there, but a strong host with little leakage can lose. DIFO++ with the balance term off loses up to 4.2 points on one Clipart task, whereas \mbox{\Method{}-H}, which relies on the host, gains 1.0 on average. \mbox{\Method{}-H} is therefore safer when the host is strong and the VLM weak.

\textbf{Few images or nearly complete label sets.} Classes with fewer than about five images can be lost. At an imbalance ratio of 50, DIFO and DIFO++ lose per-class accuracy, and the gate opens on 9 of 36 complete targets (all Clipart), which lose 6 to 14 points (Supplement~\ref{sec:results}). If few classes are missing, the errors of the test outweigh the gain.

\textbf{Scope.} \Method{} changes only which class is predicted and leaves the features as they are. It assumes that all target classes are known to the source, and it is transductive, like SFDA itself. Our experiments cover \mbox{ResNet-50} hosts and one VLM; larger VLMs raise partial-set accuracy~\cite{tarashima2025vilaad}, but we have not tested \Method{} with them. The VLM was chosen as the judge on these benchmarks. The held-out runs (\cref{sec:protocol}) support this choice for new hosts, not for new targets. On 400 new class sets of \mbox{DomainNet-126} the test makes about as many errors as in \cref{tab:judge} (Supplement~\ref{sec:s-evidence}), but new domains remain to be tested.

\section{Conclusion}\label{sec:conclusion}
We have studied source-free domain adaptation when the target lacks some source classes and the model is not told. Six published methods then send 11--53\% of their predictions to absent classes, partly because their training works against empty classes. \Method{} asks the unadapted VLM which classes exist and the adapted model how frequent they are. On saved outputs it takes a fraction of a second. It needs no training, improves all six methods on all 21 partial-set tasks and changes no prediction on complete targets.

The existence test could be fed back into adaptation, for instance by restricting the balance term to the classes that pass it, or combined with methods that reject images of unknown classes~\cite{qu2024lead,li2026beyond}. The idea may apply more widely: an assumption made in adaptation could be checked by a model that was not adapted under it.

\section*{Acknowledgments}
Y. C. Hum posed the research question, designed the method, and ran all experiments. Two generative AI systems were used under his direction. Claude (Opus 5.5 and 5.6, Anthropic) was used to draft and edit the text of all sections, to help develop the method in Section 4, the code that runs it, and the proofs in the supplement, to check the proofs, and to write and run the analysis code for the figures and tables. ChatGPT (GPT-6.2 Sol and GPT-6.3 Astra, OpenAI) was used to check the code, the language, the mathematics, the reported numbers and the references. All authors take responsibility for the content. This research received no external funding.

{\linepenalty=1000
\bibliographystyle{IEEEtran}
\bibliography{references}
\par}

\clearpage
\markboth{Supplementary Material}{Supplementary Material}
\renewcommand{\topfraction}{.95}\renewcommand{\dbltopfraction}{.95}\renewcommand{\textfraction}{.05}\renewcommand{\floatpagefraction}{.75}\renewcommand{\dblfloatpagefraction}{.75}
\setcounter{topnumber}{4}\setcounter{dbltopnumber}{4}\setcounter{totalnumber}{6}
\makeatletter\setlength{\@dblfptop}{0pt}\setlength{\@dblfpsep}{20pt}\setlength{\@dblfpbot}{0pt plus 1fil}\makeatother
\setcounter{section}{0}\setcounter{subsection}{0}\setcounter{table}{0}\setcounter{figure}{0}\setcounter{equation}{0}\setcounter{theorem}{0}\setcounter{assumption}{0}
\renewcommand{\thetable}{S\arabic{table}}\renewcommand{\thefigure}{S\arabic{figure}}\renewcommand{\thesection}{S\arabic{section}}\renewcommand{\theequation}{S\arabic{equation}}
\renewcommand{\thesubsection}{\thesection.\arabic{subsection}}\renewcommand{\thesubsectiondis}{\thesection.\arabic{subsection}}
\renewcommand{\thetheorem}{S\arabic{theorem}}\renewcommand{\theassumption}{S\arabic{assumption}}
\renewcommand{\theHsection}{S\arabic{section}}\renewcommand{\theHsubsection}{\theHsection.\arabic{subsection}}
\renewcommand{\theHtable}{S\arabic{table}}\renewcommand{\theHfigure}{S\arabic{figure}}\renewcommand{\theHequation}{S\arabic{equation}}
\renewcommand{\theHtheorem}{S\arabic{theorem}}\renewcommand{\theHassumption}{S\arabic{assumption}}
\restoretitle
\IEEEtitleabstractindextext{}
\title{Supplementary Material\\[6pt]\parbox{0.95\textwidth}{\centering\Large Rare or Absent? Label-Shift Correction for\\ Source-Free Domain Adaptation with Possibly Missing Classes}}
\author{Yan~Chai~Hum, Wenfeng~Fan, Jing~Jie~Tan, Hamam~Mokayed, Lei~Liu, \mbox{Wun-She}~Yap, and~Yoong~Choon~Chang}
\maketitle
\pdfbookmark[0]{Supplementary Material}{part.supp}
\noindent This document contains the proofs, the details needed to repeat the experiments, and additional results. \Cref{tab:s-map} links each claim of the main paper to its evidence. ``Main'' marks the sections, tables, figures and equations of the main paper, and numbers that start with S refer to this document. As in the main paper, a \emph{host} is an SFDA method whose outputs we correct, and \mbox{\Method{}-H} is the variant of our method that uses the host alone.
\begin{table*}[t]
\centering\footnotesize\setlength{\tabcolsep}{5pt}
\caption{\textbf{The main paper supports every claim; this document adds proofs and details.}\\ Where each claim is supported}
\label{tab:s-map}
\begin{threeparttable}
\begin{tabular*}{\textwidth}{@{\extracolsep{\fill}}L{0.34\textwidth}L{0.25\textwidth}L{0.365\textwidth}@{}}
\toprule
Claim & Support in the main paper & Added here \\
\midrule
SFDA methods leak onto absent classes, and their training objective is a main cause. & Main Fig.~\ref{fig:motivation}(a), Main Proposition~\ref{prop:balance} & proof (\cref{sec:s-p1}), settings of the hosts (\cref{sec:s-hosts}) \\
\addlinespace[2pt]
The VLM can tell which classes exist, whereas a frequency cut is not reliable. & Main Fig.~\ref{fig:motivation}(b) and (c), Main Table~\ref{tab:judge}, Main Theorem~\ref{thm:support} & proof (\cref{sec:s-t1}), evidence of every class on all targets (\cref{fig:s-evidence}) \\
\addlinespace[2pt]
One fixed setting improves every host on every partial-set task. & Main Tables~\ref{tab:main} and~\ref{tab:oh}, Main Fig.~\ref{fig:when} & results by task (\cref{tab:s-dn}), confidence intervals and seeds (\cref{tab:s-stats}), recall by class (\cref{tab:s-visda}) \\
\addlinespace[2pt]
Existence and frequency need different treatment. & Main Table~\ref{tab:compare}, Main Theorems~\ref{thm:em} and~\ref{thm:risk}, Main Proposition~\ref{prop:softhard} & proofs (\cref{sec:s-t2,sec:s-cons,sec:s-t3,sec:s-p2}), LAME for all neighbourhood sizes (\cref{tab:s-lame}) \\
\addlinespace[2pt]
Complete targets are left unchanged. & Main Fig.~\ref{fig:analysis}(a) & the nine targets in detail (\cref{fig:s-evidence}(b)) \\
\addlinespace[2pt]
The two constants carry over to other hosts and benchmarks. & Main Table~\ref{tab:main}, Main Fig.~\ref{fig:analysis}(b) & how they were set (\cref{sec:s-const}), all thresholds (\cref{tab:s-theta}) \\
\addlinespace[2pt]
Correcting an uninformed host is usually better than informing it. & Main Table~\ref{tab:told} & informed hosts and unadapted models with \Method{} (\cref{tab:s-off}) \\
\addlinespace[2pt]
The correction needs a few images per class and several missing classes. & Main Figs.~\ref{fig:when}(c) and~\ref{fig:analysis}(c) and (d), Main Section~\ref{sec:limits} & numbers behind the figures, a third host, and long-tailed complete targets (\cref{tab:s-lt,tab:s-size,tab:s-kt}) \\
\bottomrule
\end{tabular*}
\end{threeparttable}
\end{table*}

\section{Notation}\label{sec:notation}
The symbols of the main paper are listed in \cref{tab:s-notation}. Some proofs need a few more, which we introduce where they are used.
\begin{table*}[t]
\centering\footnotesize\setlength{\tabcolsep}{4pt}
\caption{\textbf{Symbols of the main paper.}\\ Grouped by the part of the method that uses them}
\label{tab:s-notation}
\begin{threeparttable}
\begin{tabular*}{\textwidth}{@{\extracolsep{\fill}}>{$}l<{$}L{0.345\textwidth}>{$}l<{$}L{0.445\textwidth}@{}}
\toprule\rule{0pt}{8.5pt}%
\cY,\ K & label set of the source model and its size & \hat e_y,\ e_y,\ m_y & evidence, its population value, mass that claims $y$ \\
\Delta_K,\ \Delta_{\Sh} & probability simplex on $\cY$ and on $\Sh$ & a_y,\ \nu_y & mean responsibility on class-$y$ images; mass from other classes \\
\PT,\ \bm\pi & target distribution and its class prior & \theta,\ \Sh & evidence threshold, estimated support \\
\cP,\ \cA,\ \KT & present classes, absent classes, $|\cP|$ & g & gate threshold \\
\bm q(x),\ \bm c(x) & posterior of the host and of the zero-shot VLM & L_n,\ \hat{\bm\pi} & average log-likelihood, maximum-likelihood prior \\
R(h),\ \Lambda(h) & risk and leakage of a classifier & \Keff(\bm\rho) & effective number of classes, $\exp H(\bm\rho)$ \\
\bar{\bm q},\ H,\ \eta & average prediction, entropy, balance weight & h_{\bm\rho} & corrected rule $\argmax_y\rho_yq_y(x)$ \\
\phi,\ M & fitting loss and bound on its derivative & \oplus & normalised geometric mean of two posteriors \\
\bm\rho & a class prior (argument of the likelihood, or fixed) & \mu(x) & host logit margin \\
r_y(x) & responsibility of class $y$ under the VLM & w_y(\bm\rho) & multiplier of an EM step \\
\bottomrule
\end{tabular*}
\end{threeparttable}
\end{table*}

\section{Proofs}\label{sec:proofs}
The proofs follow the order of the main paper. Where the argument is longer than a few lines, we sketch it first. The symbol~\IEEEQEDclosed{} marks the end of a proof.

\subsection{Proof of Main Proposition~\ref{prop:balance}}\label{sec:s-p1}
Take a class $a$, for instance an absent one, and shift every prediction slightly towards it. The fitting loss then grows at a rate of at most $M$, whereas the entropy term falls at a rate that becomes unbounded as the mass on $a$ goes to zero. A stationary point has to balance the two, and it can only do so if $a$ keeps some mass.

To make this precise, fix $a\in\cY$, let $\bm v_a$ be the vertex of $\Delta_K$ that puts all mass on class $a$, and set $\bm q_\epsilon(x)=(1-\epsilon)\bm q(x)+\epsilon\bm v_a$, so that $\bar{\bm q}_\epsilon=(1-\epsilon)\bar{\bm q}+\epsilon\bm v_a$. At a stationary point the one-sided derivative of the objective along this path cannot be negative at $\epsilon=0$. At $\bm q_\epsilon(x)$ the path moves towards $\bm v_a$ with speed $1/(1-\epsilon)$, so by assumption $\phi(\bm q_\epsilon(x);x)-\phi(\bm q(x);x)\le\int_0^\epsilon\frac{M}{1-t}\,dt=-M\log(1-\epsilon)$ for every image with a finite loss. Taking the expectation and dividing by $\epsilon$ shows that the fitting term contributes at most $M$ at $\epsilon=0$. For the balance term, first suppose that $\bar q_a>0$. The entries of $\bm v_a-\bar{\bm q}$ sum to zero, which gives
\begin{equation}\label{eq:s-balance}
\begin{aligned}
\tfrac{d}{d\epsilon}\big[-\eta H(\bar{\bm q}_\epsilon)\big]_{\epsilon=0}
&=\eta\textstyle\sum_y(1+\log\bar q_y)(\bm v_a-\bar{\bm q})_y\\
&=\eta\big(\log\bar q_a+H(\bar{\bm q})\big).
\end{aligned}
\end{equation}
If $\bar q_a=0$ instead, coordinate $a$ contributes $\eta\,\epsilon\log\epsilon$, whose right derivative at $0$ is $-\infty$. The other coordinates have finite derivatives, so the objective decreases along the path and the point is not stationary. Every stationary point therefore has $\bar q_a>0$ and satisfies $M+\eta(\log\bar q_a+H(\bar{\bm q}))\ge0$, or equivalently $\bar q_a\ge\exp(-H(\bar{\bm q})-M/\eta)$. The second inequality of the proposition follows from $H(\bar{\bm q})\le\log K$.

It remains to find $M$ for the usual losses. For cross-entropy to a label $y$ we have $\phi(\bm q)=-\log q_y$, whose derivative towards $\bm v_a$ is $1$ if $a\ne y$ and $1-1/q_y\le0$ if $a=y$. For $\phi(\bm q)=\KL(\bm t\|\bm q)$ the derivative is $1-t_a/q_a\le1$, and for a weighted sum of such terms $M$ is the sum of the weights. \hspace*{\fill}~\IEEEQEDclosed

The number of target images does not appear anywhere in this argument. Collecting more images leaves the floor where it is, whereas a smaller balance weight $\eta$ lowers it. The floor holds for the average prediction and does not by itself imply wrong labels. If every image of a two-class problem belongs to class 1 and is predicted as $(0.6,0.4)$, both classes lie above the floor for $M=\eta=1$, yet no image leaks. The runs without the balance term show that it adds to the leakage.

\emph{Other fitting terms.} Some hosts add terms that the proposition does not cover directly. SHOT also minimises the entropy $H(\bm q(x))$ of every prediction. Near zero, the derivative of this entropy is as steep as that of the balance term. We therefore change the path. Instead of moving all predictions a little, we move a few of them halfway: on a set of images of probability $s$ whose average prediction is $\bar{\bm q}$, we replace $\bm q(x)$ by $\frac12(\bm q(x)+\bm v_a)$. Such sets exist by Lyapunov's convexity theorem if no single image has positive probability. The average becomes $(1-\epsilon)\bar{\bm q}+\epsilon\bm v_a$ with $\epsilon=s/2$, so \cref{eq:s-balance} still applies. At each of these images, cross-entropy, KL divergence and entropy each grow by at most $\log2$, so a term of unit weight adds at most $s\log2=2\epsilon\log2$ to the objective. A point that is stationary for such changes as well has the same floor with $M=2\log2$ per unit of weight, which gives $M=2\log2\cdot(1+0.3)\approx1.80$ for the weights of SHOT. \mbox{ProDe-V}, DIFO and DIFO++ maximise the mutual information between host and VLM with a weight $\omega$. If class $a$ is empty, the mixture lowers the mutual information at a rate equal to its current value, which is at most $\log K$, so this term cannot empty a class either. The public code, however, first averages the joint matrix of the two models with its transpose. We analyse this version for the whole target, with strictly positive VLM outputs and without the small constants that the code adds inside the logarithms. With the constants of the code, all derivatives at zero are finite, so the result describes the ideal objective and not the code itself. The term then costs $\omega c_0\,\epsilon\log(1/\epsilon)$ along the mixture, up to terms of order $\epsilon$, where $c_0$ is the average probability that the VLM gives to all empty classes together. The balance term gains $\eta\,\epsilon\log(1/\epsilon)$. No class can therefore be emptied if $\eta>\omega c_0$, or if $\eta>\omega c_0+0.05$ for DIFO++, which also has an entropy term of that weight. When the absent classes are the empty ones, the zero-shot VLM gives $c_0\le0.31$ on all ten targets; the hosts use tuned versions of its predictions, so this value is only an indication. The condition then holds for DIFO and DIFO++ ($\eta=\omega=1$) and for \mbox{ProDe-V} on Office-Home ($\eta=1$, $\omega=1.3$). It fails for \mbox{ProDe-V} on \mbox{VisDA-C} ($\eta=0.1$, $\omega=1$), where the argument is inconclusive. Where the condition holds, we show only that no class is emptied, not that the floor of the proposition holds.

\emph{How close trained hosts come.} The proposition is about stationary points of the objective, which training only approximates. On Office-Home, 56\% of the absent classes lie above the floor for $M=\eta=1$ with SHOT (86\% for $M=1.80$), but only 3\% with DIFO. The proposition explains why absent classes keep mass and why a balance term increases it, but not by how much. Without the term, the average prediction for the median absent class falls from 53 to 23\% of $1/K$ for SHOT, from 40 to 9\% for \mbox{ProDe-V}, from 14 to 1.4\% for DIFO and from 13 to 1.3\% for DIFO++.

\subsection{Proof of Main Theorem~\ref{thm:support}}\label{sec:s-t1}
The score has to be high for present classes even if they are rare, low for absent classes, and stable when it is computed from a finite target. The first two are properties of the population and are shown in (a) and (b). Part (c) bounds the sampling error, and part (d) turns this bound into a statement about the decisions.

Fix a class $y$ and let $r=r_y(X)\in[0,1]$ be its responsibility. Then $m=\E[r]$ is the mass that claims the class and $e=\E[r^2]/m$ its evidence. We omit the index $y$ where this causes no confusion.

\emph{(a)} The law of total expectation gives $\E[r]=\pi_ya_y+\nu_y$. For the numerator we keep only the images of class $y$ and apply Jensen's inequality, $\E[r^2]\ge\pi_y\E[r^2\mid Y=y]\ge\pi_ya_y^2$. Dividing this bound by $\E[r]$ proves the claim.

\emph{(b)} Since $r^2\le r\,\sup_xr_y(x)$, we have $\E[r^2]\le(\sup_xr_y(x))\,\E[r]$.

\emph{(c)} The error of the empirical score can be written with one centred variable. Let $z=r(r-e)$, so that $\E[z]=\E[r^2]-em=0$, and let $\bar z$ and $\bar r$ be the averages of $z$ and $r$ over the target images. Then
\begin{equation}\label{eq:ratio}
\hat e-e=\frac{\frac1n\sum_ir_y(x_i)^2}{\bar r}-e=\frac{\bar z}{\bar r}.
\end{equation}
Because $r$ and $|r-e|$ are at most $1$, we have $|z|\le1$, and $\E[z^2]$ and $\E[r^2]$ are both at most $m$. By Bernstein's inequality in its sub-gamma form~\cite{boucheron2013concentration}, each of the three events
\begin{equation}\label{eq:bern}
\begin{gathered}
\bar z>u,\quad\bar z<-u,\quad\bar r<m-u,\\
\text{with}\quad u=\sqrt{2m\ell/n}+\ell/(3n),
\end{gathered}
\end{equation}
has a probability of at most $\exp(-\ell)$. A union bound over the three events and all $K$ classes gives a failure probability of at most $3K\exp(-\ell)=\delta$.

For $nm\ge10\,\ell$ the second term of $u$ is small compared with the first: $\ell/n\le m/10$ implies $\ell/(3n)\le\frac13\sqrt{m/10}\sqrt{\ell/n}\le0.1055\sqrt{m\ell/n}$, so that $u\le\varepsilon m$ with $\varepsilon=1.52\sqrt{\ell/(nm)}\le0.481$. If none of the events in \cref{eq:bern} occurs, then $\bar r\ge m-u>0$ and
\begin{equation}\label{eq:s-conc}
|\hat e-e|\le\frac{u}{m-u}\le\frac{\varepsilon}{1-\varepsilon}\le\frac{1.52}{0.519}\sqrt{\frac{\ell}{nm}}<3\sqrt{\frac{\ell}{nm}} .
\end{equation}

\emph{(d)} We stay on the event of (c), which has probability at least $1-\delta$, and take a class with $\gamma=|e_y-\theta|>0$ and $nm_y\ge9\,\ell/\gamma^2$. Since $e_y\in[0,1]$ and $\theta=0.2$, we have $\gamma\le0.8$ and $nm_y\ge14\,\ell$, so (c) applies. Since the last inequality in \cref{eq:s-conc} is strict, $|\hat e_y-e_y|<\gamma$. If $e_y>\theta$, then $\hat e_y>e_y-\gamma=\theta$ and $y\in\Sh$. If $e_y<\theta$, then $\hat e_y<e_y+\gamma=\theta$ and $y\notin\Sh$. \hspace*{\fill}~\IEEEQEDclosed

Being rare does not in itself endanger a class. The target size enters the bounds only through $n\,m_y$, the expected total responsibility for the class. For a fixed $\bm\rho$, the share of the class enters (a) only through the ratio $\nu_y/\pi_y$. A class is at risk if it has too few images or if other classes contribute too much to its mass. The theorem shows what the error depends on. It should not be used to plan the size of a target, because its constants are conservative. With 65 classes and $\delta=0.05$, part (c) starts at $n\,m_y=83$, and part (d) needs $n\,m_y$ of about 7{,}400 if $e_y$ is $0.1$ away from $\theta$. In our experiments, 20 images per class were enough (\cref{tab:s-size}).

\subsection{Proof of Main Theorem~\ref{thm:em} and Main Corollary~\ref{cor:pada}}\label{sec:s-t2}
Parts (a) to (c) are standard facts about EM for mixture weights~\cite{dempster1977em,saerens2002adjusting}, which we include for completeness. The map in (a) and the multiplier $w_y$ in (b) are those of Main~(\ref{eq:mle}) and~(\ref{eq:em}). Part (d) rests on an exact expression for the gap in likelihood, which telescopes over the iterations.

Let $S=\Sh$, let $\bm q_i=(q_y(x_i))_{y\in S}$ be the posteriors of image $i$ on $S$, and let $r_{iy}(\bm\rho)=\rho_yq_{iy}/\inner{\bm\rho}{\bm q_i}$ be the responsibility of class $y$ for this image under the prior $\bm\rho$. An EM step, Main~(\ref{eq:em}), replaces $\bm\rho$ by the average responsibility $\rho'_y=\frac1n\sum_ir_{iy}(\bm\rho)$.

\emph{(a)} Each map $\bm\rho\mapsto\log\inner{\bm\rho}{\bm q_i}$ is the logarithm of a linear function and hence concave, and $L_n$ is the average of these maps.

\emph{(b)} For a concave objective the Karush--Kuhn--Tucker conditions are necessary and sufficient. Here they require a number $\tau$ with $w_y(\hat{\bm\pi})\le\tau$ for all $y\in S$ and equality where $\hat\pi_y>0$. If we multiply by $\hat\pi_y$ and sum over $y$, we obtain $\tau=\frac1n\sum_i\inner{\hat{\bm\pi}}{\bm q_i}/\inner{\hat{\bm\pi}}{\bm q_i}=1$, which is the stated condition. It also follows that a maximiser is a fixed point of EM.

\emph{(c)} Let $\bm\rho$ be in the relative interior of the simplex on $S$, let $\bm\rho'$ be the next iterate, and let $\bm\rho''$ be any interior point. By Jensen's inequality,
\begin{equation}\label{eq:s-jensen}
\begin{aligned}
L_n(\bm\rho'')-L_n(\bm\rho)&=\frac1n\sum_i\log\sum_yr_{iy}(\bm\rho)\frac{\rho''_y}{\rho_y}\\
&\ge\sum_y\rho'_y\log\frac{\rho''_y}{\rho_y}.
\end{aligned}
\end{equation}
For $\bm\rho''=\bm\rho'$ the right-hand side equals $\KL(\bm\rho'\|\bm\rho)$, which is positive unless $\bm\rho'=\bm\rho$. Starting from the uniform prior, all iterates are interior, because $q_{iy}>0$.

\emph{(d)} Let $\bm s_i=\bm r_i(\hat{\bm\pi})$ be the responsibilities at the maximiser. By (b), their average is $\hat{\bm\pi}$. For $y$ in the support of $\hat{\bm\pi}$,
\begin{equation}\label{eq:s-ratio}
\log\frac{\inner{\hat{\bm\pi}}{\bm q_i}}{\inner{\bm\rho}{\bm q_i}}=\log\frac{\hat\pi_y}{\rho_y}+\log\frac{r_{iy}(\bm\rho)}{s_{iy}} .
\end{equation}
Averaging over $y$ with weights $s_{iy}$ and then over $i$ yields
\begin{equation}\label{eq:gap}
L_n(\hat{\bm\pi})-L_n(\bm\rho)=\KL(\hat{\bm\pi}\|\bm\rho)-\frac1n\sum_i\KL(\bm s_i\|\bm r_i(\bm\rho)) .
\end{equation}
The averages of $\bm s_i$ and $\bm r_i(\bm\rho)$ are $\hat{\bm\pi}$ and $\bm\rho'$, so by the joint convexity of the KL divergence the last average is at least $\KL(\hat{\bm\pi}\|\bm\rho')$. For two consecutive iterates of EM this means
\begin{equation}\label{eq:s-step}
L_n(\hat{\bm\pi})-L_n(\bm\rho^{(t)})\le\KL(\hat{\bm\pi}\|\bm\rho^{(t)})-\KL(\hat{\bm\pi}\|\bm\rho^{(t+1)}).
\end{equation}
If we sum \cref{eq:s-step} over $t=0,\dots,T-1$, the right-hand side telescopes and is at most $\KL(\hat{\bm\pi}\|\bm\rho^{(0)})$. Each of the $T$ terms on the left is at least the final gap $L_n(\hat{\bm\pi})-L_n(\bm\rho^{(T)})$, because the gap never grows by (c). The bound follows after division by $T$, since $\KL(\hat{\bm\pi}\|\bm\rho^{(0)})=\log|S|-H(\hat{\bm\pi})=\log(|S|/\Keff(\hat{\bm\pi}))$ for the uniform start on $S$.

For the corollary, let $S=\cY$ and start from the uniform prior. Then $\inner{\bm\rho^{(0)}}{\bm q_i}=1/K$ and $r_{iy}=q_{iy}$, so $\rho^{(1)}_y=\frac1n\sum_iq_{iy}$. \hspace*{\fill}~\IEEEQEDclosed

Up to scale, PADA and BA$^3$US use these class weights, which means that they stop after the first step towards the maximum-likelihood prior.

\subsection{Consistency of the prior}\label{sec:s-cons}
As the target grows, the estimated prior should approach the true one, provided that the test has kept every present class. Main Assumption~\ref{ass:calib} is not enough for this. We also need bounded logits, and the class densities must be linearly independent, since otherwise two different priors could produce the same target.
\begin{assumption}\label{ass:reg}
(i) The densities $\{p_y\}_{y\in\Sh}$ are linearly independent on the support of the target marginal~\cite{yakowitz1968identifiability}. (ii) The host's logits are bounded.
\end{assumption}
\begin{theorem}\label{thm:cons}
Let the host and $\Sh\supseteq\cP$ be fixed and let $x_1,\dots,x_n$ be i.i.d.\ from $\PT$. Under Main Assumption~\ref{ass:calib} and \cref{ass:reg}, $\bm\pi$ is the unique maximiser of the population likelihood on $\Delta_{\Sh}$, and every sequence of maximisers satisfies $\hat{\bm\pi}_n\to\bm\pi$ almost surely. By Main Theorem~\ref{thm:risk}, $R(h_{\hat{\bm\pi}_n})\to R(h_{\bm\pi})$.
\end{theorem}
\emph{Proof.} Let $p_{\bm\rho}=\sum_y\rho_yp_y$ be the density of a target with prior $\bm\rho$, and let $p_\Sigma=\sum_kp_k$. Main Assumption~\ref{ass:calib} gives $p_{\bm\rho}=p_\Sigma\inner{\bm\rho}{\bm q}$, so the population likelihood $L$ satisfies $L(\bm\rho)-L(\bm\pi)=-\KL(p_{\bm\pi}\|p_{\bm\rho})\le0$. Equality requires $\sum_y(\rho_y-\pi_y)p_y=0$ almost everywhere, hence $\bm\rho=\bm\pi$ by \cref{ass:reg}(i), and the maximiser is unique.

Bounded logits give $0<\underline q\le q_y\le1$, which makes $\bm\rho\mapsto\log\inner{\bm\rho}{\bm q(x)}$ Lipschitz in $\|\cdot\|_1$ with constant $1/\underline q$ that does not depend on $x$. The strong law of large numbers on a finite net of the simplex therefore extends to uniform almost-sure convergence of $L_n$ to $L$. Since the simplex is compact and the maximiser of $L$ is unique, $\hat{\bm\pi}_n\to\bm\pi$~\cite{newey1994large}. \hspace*{\fill}~\IEEEQEDclosed

The theorem treats the host as fixed before the images are drawn. In our protocol, as usual in SFDA, the host was adapted to the same images, so the result describes an ideal case. \Cref{sec:s-t1} is affected only through $\bm\rho$, since the VLM has not seen the target.

\subsection{Proof of Main Theorem~\ref{thm:risk}}\label{sec:s-t3}
We begin with the optimality of $h_{\bm\pi}$. Main Assumption~\ref{ass:calib} gives $q_y=p_y/p_\Sigma$ with $p_\Sigma=\sum_kp_k$. For $y\in\cP$ it follows that $\PT(Y=y\mid x)\propto\pi_yp_y(x)\propto\pi_yq_y(x)$, and for $y\in\cA$ both sides vanish. The rule $h_{\bm\pi}$ thus maximises the true posterior at every image and never predicts an absent class.

For the bound, let $h^\star=h_{\bm\pi}$ and $\hat h=h_{\bm\rho}$. The two rules have the same loss wherever they agree, so only the set $\mathcal E$ of target images with $\hat h(x)\neq h^\star(x)$ matters. With $R(h)=1-\int\pi_{h(x)}p_{h(x)}(x)\,dx$,
\begin{equation}\label{eq:s-excess}
R(\hat h)-R(h^\star)=\int_{\mathcal E}\big[\pi_{h^\star}p_{h^\star}-\pi_{\hat h}p_{\hat h}\big](x)\,dx .
\end{equation}
On $\mathcal E$ the rule $\hat h$ maximises $\rho_yp_y(x)$, so $\rho_{h^\star}p_{h^\star}-\rho_{\hat h}p_{\hat h}\le0$. We subtract this quantity, which can only increase the integrand, and obtain
\begin{equation}\label{eq:s-point}
\begin{aligned}
\pi_{h^\star}p_{h^\star}-\pi_{\hat h}p_{\hat h}&\le(\pi_{h^\star}-\rho_{h^\star})p_{h^\star}+(\rho_{\hat h}-\pi_{\hat h})p_{\hat h}\\
&\le\textstyle\sum_y|\rho_y-\pi_y|\,p_y(x).
\end{aligned}
\end{equation}
Integration gives $\|\bm\rho-\bm\pi\|_1$. For the last statement of the theorem, split the sum over $\cP\cap\Sh$, $\Sh\setminus\cP$ and $\cP\setminus\Sh$. \hspace*{\fill}~\IEEEQEDclosed

The constant $1$ in front of the norm cannot be improved in general. If two classes have the same density and the estimated prior only just favours the wrong one, the excess risk approaches the bound. The bound is uninformative when it exceeds $1$. This is the case for the uniform prior of the host on balanced targets with 25 of 65 or 40 of 126 classes, where it equals 1.23 and 1.37. The theorem shows which errors matter, not how large the gain will be.

\subsection{Proof of Main Proposition~\ref{prop:softhard}}\label{sec:s-p2}
\emph{(a)} Suppose that the host predicts $j$ and the corrected rule $h_{\bm\rho}$ predicts $i\neq j$. Then $\rho_iq_i(x)\ge\rho_jq_j(x)$, and therefore $\log q_j(x)-\log q_i(x)\le\log(\rho_i/\rho_j)\le\log(\max_k\rho_k/\rho_j)$. Differences of log-posteriors equal differences of logits, and $j$ has the largest logit, so the left-hand side is at least $\mu(x)$. \emph{(b)} The corrected rule only predicts classes in $\Sh$, which does not contain $j$. \hspace*{\fill}~\IEEEQEDclosed

\section{Data, training and implementation}\label{sec:repro}
\subsection{Targets}
A partial-set target keeps the first classes in alphabetical order, 25 of 65 on Office-Home~\cite{venkateswara2017officehome}, 40 of 126 on \mbox{DomainNet-126}~\cite{peng2019domainnet,saito2019mme} and 6 of 12 on \mbox{VisDA-C}~\cite{peng2018visda}, where we use both directions as in~\cite{liang2022shotpp}. \Cref{tab:s-data} lists the ten targets that result. As usual in SFDA, a host adapts to all unlabelled images of a target and is then evaluated on the same images. We treat \mbox{DomainNet-126} as the long-tailed benchmark because its largest present class can have 44 times as many images as its smallest one, whereas this factor is at most 7 on the other two benchmarks.

The constants of the method were set on separate development targets. These are random subsets of 10, 15, 25, 35 and 40 classes from the Art, Clipart and Product domains of Office-Home, with six tasks for each size. DIFO was adapted to each target separately.
\begin{table}[t]
\centering\footnotesize\setlength{\tabcolsep}{3.4pt}
\caption{\textbf{Three of the four \mbox{DomainNet-126} targets are long-tailed: the largest class has 13 to 44 times as many images as the smallest.}\\ Size and class imbalance of the ten targets}
\label{tab:s-data}
\begin{threeparttable}
\begin{tabular*}{\columnwidth}{@{\extracolsep{\fill}}llcccc@{}}
\toprule
Benchmark & Target & Classes & Partial & Complete & Imbalance \\
\midrule
Office-Home & Art & 25/65\phantom{0} & \phantom{0}1{,}089 & \phantom{00}2{,}427 & \phantom{0}7 \\
 & Clipart & 25/65\phantom{0} & \phantom{0}1{,}675 & \phantom{00}4{,}365 & \phantom{0}2 \\
 & Product & 25/65\phantom{0} & \phantom{0}1{,}785 & \phantom{00}4{,}439 & \phantom{0}2 \\
 & Real World & 25/65\phantom{0} & \phantom{0}1{,}811 & \phantom{00}4{,}357 & \phantom{0}3 \\
\mbox{DomainNet-126} & clipart & 40/126 & \phantom{0}4{,}768 & \phantom{0}18{,}523 & 13 \\
 & painting & 40/126 & \phantom{0}7{,}662 & \phantom{0}30{,}042 & 44 \\
 & real & 40/126 & 21{,}148 & \phantom{0}69{,}622 & \phantom{0}4 \\
 & sketch & 40/126 & \phantom{0}4{,}685 & \phantom{0}24{,}147 & 24 \\
\mbox{VisDA-C} & synthetic & \phantom{0}6/12\phantom{0} & 74{,}866 & 152{,}397 & \phantom{0}2 \\
 & real & \phantom{0}6/12\phantom{0} & 28{,}978 & \phantom{0}55{,}388 & \phantom{0}5 \\
\bottomrule
\end{tabular*}
\begin{tablenotes}[flushleft]\footnotesize\setlength{\labelsep}{0pt}\scriptspace=0pt
\item Partial and Complete give the number of images. Imbalance is the size of the largest present class divided by that of the smallest in the partial-set target.
\end{tablenotes}
\end{threeparttable}
\end{table}
\begin{table*}[t]
\centering\footnotesize\setlength{\tabcolsep}{3pt}
\caption{\textbf{\Method{} corrects a target in a fraction of a second, whereas adapting a host takes two minutes to almost seven hours.}\\ Official settings of the six hosts on Office-Home, and time per task on all benchmarks}
\label{tab:s-hosts}
\begin{threeparttable}
\begin{tabular*}{\textwidth}{@{\extracolsep{\fill}}llccclccc@{}}
\toprule
& & Learning & & Balance & & \multicolumn{3}{c}{Time (minutes)} \\
\cmidrule(l){7-9}
Host & Guidance & rate & Epochs & weight & Other official weights & Office-Home & \mbox{DomainNet-126} & \mbox{VisDA-C} \\
\midrule
SHOT~\cite{liang2020shot} & source only & 0.01\phantom{0} & 15 & 1.0 & pseudo-label 0.3, entropy 1.0 & \phantom{0}2--8\phantom{0} & \phantom{00}8--32\phantom{0} & \phantom{0}42--112 \\
\mbox{CoWA-JMDS}~\cite{lee2022cowa} & source only & 0.01\phantom{0} & 30 & implicit & mixup $\alpha$ 0.3 & \phantom{0}6--15 & \phantom{0}11--42\phantom{0} & \phantom{0}54--136 \\
TPDS~\cite{tang2024tpds} & source only & 0.01\phantom{0} & 15 & 0.5 & MI 1.0 & \phantom{0}5--11 & \phantom{0}28--249 & 183--412 \\
\mbox{ProDe-V}~\cite{tang2025prode} & CLIP \mbox{ViT-B/32} & 0.005 & 30 & 1.0 & IIC 1.3, CE 0.4 & \phantom{0}5--15 & \phantom{0}17--71\phantom{0} & \phantom{0}44--114 \\
DIFO~\cite{tang2024difo} & CLIP \mbox{ViT-B/32} & 0.01\phantom{0} & 15 & 1.0 & pseudo-label 0.4, MI 1.0 & \phantom{0}5--11 & \phantom{0}14--52\phantom{0} & \phantom{0}60--152 \\
DIFO++~\cite{tang2026difopp} & CLIP \mbox{ViT-B/32} & 0.01\phantom{0} & 15 & 1.0 & pseudo-label 0.4, MI 1.0, entropy 0.05 & \phantom{0}6--17 & \phantom{0}23--94\phantom{0} & \phantom{0}65--163 \\
\midrule
\Method{} (ours) & \multicolumn{5}{l}{post hoc, CPU; median time per target} & 3\,ms & 91\,ms & 25\,ms \\
\bottomrule
\end{tabular*}
\begin{tablenotes}[flushleft]\footnotesize\setlength{\labelsep}{0pt}\scriptspace=0pt
\item Settings for Office-Home, taken from the official files. All hosts use a \mbox{ResNet-50} and stochastic gradient descent with Nesterov momentum 0.9, weight decay $10^{-3}$, batch size 64 and seed 2020 (2021 and 2022 in \cref{tab:s-stats}). The VLM-guided hosts use CLIP \mbox{ViT-B/32} with four learnable prompt tokens initialised as ``a photo of a''. The last columns give the minutes per task needed to adapt the host and save its outputs on one GPU (RTX A6000 for Office-Home, A40 for the others). MI: mutual information; IIC: invariant information clustering; CE: cross-entropy.
\end{tablenotes}
\end{threeparttable}
\end{table*}

\subsection{Source models}
The hosts share one source model per source domain, a \mbox{ResNet-50}~\cite{he2016resnet} with batch normalisation and a weight-normalised classifier. Its bottleneck has 512 dimensions on Office-Home and \mbox{VisDA-C} and 256 on \mbox{DomainNet-126}. We trained it on all source classes with the recipe of SHOT~\cite{liang2020shot}: stochastic gradient descent (momentum 0.9, weight decay $10^{-3}$), label smoothing 0.1 and batch size 64. We used 90\% of the source images for training and 10\% for validation. The learning rate was 0.01 on Office-Home (50 epochs) and \mbox{DomainNet-126} (15 epochs) and 0.001 on \mbox{VisDA-C} (10 epochs).

\subsection{Hosts}\label{sec:s-hosts}
We ran TPDS, DIFO and \mbox{ProDe-V} with the public code base of their authors, SHOT and \mbox{CoWA-JMDS} with the versions in the same code base, and DIFO++ with its own official code. Apart from the changes described here, all use the default settings, which \cref{tab:s-hosts} lists for Office-Home. We did not tune any of them. Besides the list of target images, we changed two settings. The backbone on \mbox{VisDA-C} is a \mbox{ResNet-50} instead of a \mbox{ResNet-101}, and the weight of the balance term is zero for the informed hosts in \cref{sec:s-informed}. TPDS has no explicit balance term on \mbox{VisDA-C}. For TPDS on \mbox{VisDA-C} real$\to$synthetic we also moved the nearest-neighbour search from the CPU to the GPU; this returns the same neighbours.

On \mbox{DomainNet-126} we ran all hosts with the script for Office-Home and \mbox{VisDA-C}. The code base also has a separate script for \mbox{DomainNet-126}, which covers all hosts except DIFO++ and is meant for source models trained with another recipe. That script trains the backbone at the full learning rate, whereas the one we used takes a tenth of it. It also gives \mbox{ProDe-V} a balance term with a weight of 0.5, whereas ours has none on this benchmark. Our results for \mbox{ProDe-V} on \mbox{DomainNet-126} are therefore those of a host without a balance term.

We also ran DIFO and DIFO++ on complete targets to compare them with published results. On \mbox{VisDA-C} synthetic$\to$real they reach 90.2 and 90.0\% per class, close to the 90.3\% that DIFO reports~\cite{tang2024difo}, although we use a \mbox{ResNet-50} and published \mbox{VisDA-C} results are commonly obtained with a \mbox{ResNet-101}. On the seven tasks of \mbox{DomainNet-126} they reach 75.8 and 76.0\%, about three points below the 78.9\% that DIFO reports for the same seven (80.0\% over all twelve). Our own source models are a likely reason, and the smaller learning rate of the backbone may be another. Each gain compares the same run before and after correction, so the settings are equal on both sides. We cannot exclude, however, that the gains would change with the other recipe.

Adapting one host to one target took between two minutes and almost seven hours. The correction takes a fraction of a second, so it can be repeated whenever the target changes.

\subsection{\Method{}}\label{sec:s-lspc}
We take the softmax of the host's centre-crop logits at temperature 1 and the softmax of the zero-shot CLIP logits, which are cosine similarities multiplied by the learned scale of CLIP. The prompt is ``a photo of a [class].'' EM stops once no entry changes by more than $10^{-7}$, or after 200 steps. The evidence is set to zero if the denominator of Main~(\ref{eq:evidence}) is below $10^{-300}$. The gate is evaluated with a tolerance of $10^{-9}$, so that it also opens when exactly one third of the classes is flagged. If no class passes the test, the predictions of the host are returned. None of this involves randomness, so the same logits always give the same predictions.

\begin{table*}[t]
\centering\footnotesize\setlength{\tabcolsep}{6pt}
\caption{\textbf{With the predictions held fixed, no 95\% confidence interval of a gain includes zero.}\\ Accuracy (\%) of each host alone and with \Method{}, and gain (points) with its bootstrap interval}
\label{tab:s-stats}
\begin{threeparttable}
\begin{tabular*}{\textwidth}{@{\extracolsep{\fill}}lccccc@{}}
\toprule
Host & Alone & +\,\Method{} & Overall gain & Per-class gain & Improved \\
\midrule
\multicolumn{6}{@{}l}{\emph{Office-Home}} \\
SHOT & 59.88 & 75.21 & +15.32 [14.82, 15.83] & +14.72 [14.19, 15.25] & 12/12 \\
\mbox{CoWA-JMDS} & 59.30 & 73.21 & +13.91 [13.42, 14.41] & +13.37 [12.87, 13.89] & 12/12 \\
TPDS & 56.86 & 75.47 & +18.61 [18.09, 19.14] & +18.63 [18.07, 19.20] & 12/12 \\
\mbox{ProDe-V} & 71.93 & 86.12 & +14.19 [13.71, 14.67] & +13.26 [12.76, 13.75] & 12/12 \\
DIFO & 84.87 & 88.49 & \phantom{0}+3.61 \phantom{0}[3.30, \phantom{0}3.92] & \phantom{0}+3.79 \phantom{0}[3.42, \phantom{0}4.15] & 12/12 \\
DIFO++ & 85.29 & 89.29 & \phantom{0}+4.00 \phantom{0}[3.68, \phantom{0}4.30] & \phantom{0}+3.99 \phantom{0}[3.64, \phantom{0}4.35] & 12/12 \\
DIFO++, seed 2021 & 85.40 & 89.23 & \phantom{0}+3.83 \phantom{0}[3.52, \phantom{0}4.14] & \phantom{0}+3.78 \phantom{0}[3.42, \phantom{0}4.15] & 12/12 \\
DIFO++, seed 2022 & 85.04 & 89.24 & \phantom{0}+4.20 \phantom{0}[3.90, \phantom{0}4.52] & \phantom{0}+4.18 \phantom{0}[3.82, \phantom{0}4.54] & 12/12 \\
\addlinespace[2.5pt]
\multicolumn{6}{@{}l}{\emph{\mbox{DomainNet-126}}} \\
SHOT & 52.23 & 70.88 & +18.66 [18.31, 19.01] & +15.07 [14.64, 15.51] & 7/7 \\
\mbox{CoWA-JMDS} & 54.23 & 68.57 & +14.34 [14.01, 14.67] & +10.53 [10.11, 10.95] & 7/7 \\
TPDS & 41.89 & 66.18 & +24.28 [23.91, 24.66] & +20.91 [20.45, 21.37] & 7/7 \\
\mbox{ProDe-V} & 77.45 & 84.31 & \phantom{0}+6.86 \phantom{0}[6.63, \phantom{0}7.08] & \phantom{0}+5.67 \phantom{0}[5.36, \phantom{0}5.99] & 7/7 \\
DIFO & 74.96 & 81.93 & \phantom{0}+6.96 \phantom{0}[6.71, \phantom{0}7.23] & \phantom{0}+4.72 \phantom{0}[4.32, \phantom{0}5.13] & 7/7 \\
DIFO++ & 75.66 & 82.08 & \phantom{0}+6.42 \phantom{0}[6.17, \phantom{0}6.68] & \phantom{0}+3.97 \phantom{0}[3.54, \phantom{0}4.38] & 7/7 \\
\addlinespace[2.5pt]
\multicolumn{6}{@{}l}{\emph{\mbox{VisDA-C}}} \\
SHOT & 52.07 & 65.04 & +12.97 [12.75, 13.19] & +11.36 [11.16, 11.57] & 2/2 \\
\mbox{CoWA-JMDS} & 52.14 & 66.82 & +14.68 [14.44, 14.93] & +12.54 [12.31, 12.78] & 2/2 \\
TPDS & 71.15 & 80.05 & \phantom{0}+8.90 \phantom{0}[8.72, \phantom{0}9.09] & \phantom{0}+6.33 \phantom{0}[6.20, \phantom{0}6.47] & 2/2 \\
\mbox{ProDe-V} & 55.07 & 71.71 & +16.64 [16.46, 16.83] & +13.79 [13.64, 13.94] & 2/2 \\
DIFO & 76.90 & 85.31 & \phantom{0}+8.40 \phantom{0}[8.23, \phantom{0}8.59] & \phantom{0}+7.05 \phantom{0}[6.89, \phantom{0}7.21] & 2/2 \\
DIFO++ & 81.12 & 88.61 & \phantom{0}+7.49 \phantom{0}[7.32, \phantom{0}7.66] & \phantom{0}+5.66 \phantom{0}[5.52, \phantom{0}5.80] & 2/2 \\
\bottomrule
\end{tabular*}
\begin{tablenotes}[flushleft]\footnotesize\setlength{\labelsep}{0pt}\scriptspace=0pt
\item The last column counts the tasks with a higher overall accuracy. The intervals come from 5{,}000 resamples of the test images.
\end{tablenotes}
\end{threeparttable}
\end{table*}
\begin{table*}[t]
\centering\footnotesize\setlength{\tabcolsep}{3.4pt}
\caption{\textbf{No neighbourhood size $k$ suits LAME on all targets: a large $k$ helps on Office-Home but lowers accuracy on complete targets.}\\ Gain over the host (points) for four values of $k$}
\label{tab:s-lame}
\begin{threeparttable}
\begin{tabular*}{\textwidth}{@{\extracolsep{\fill}}l cccc cccc cccc cccc@{}}
\toprule
& \multicolumn{4}{c}{Office-Home} & \multicolumn{4}{c}{\mbox{DomainNet-126}} & \multicolumn{4}{c}{\mbox{DomainNet-126}, per class} & \multicolumn{4}{c}{\mbox{VisDA-C}, per class} \\
\cmidrule(lr){2-5}\cmidrule(lr){6-9}\cmidrule(lr){10-13}\cmidrule(l){14-17}
Host \hfill $k=$ & 5 & 10 & 20 & 40 & 5 & 10 & 20 & 40 & 5 & 10 & 20 & 40 & 5 & 10 & 20 & 40 \\
\midrule
SHOT & +0.4 & +0.9 & \phantom{0}+3.0 & \phantom{0}+8.0 & +3.9 & \phantom{0}+6.4 & \phantom{0}+9.9 & +12.3 & +3.8 & \phantom{0}+5.9 & \phantom{0}+8.0 & \phantom{0}+7.9 & +0.4 & +0.6 & +0.7 & +1.3 \\
\mbox{CoWA-JMDS} & +1.7 & +3.6 & \phantom{0}+7.8 & +11.8 & +7.8 & +10.8 & +11.8 & \phantom{0}+9.9 & +7.1 & \phantom{0}+9.3 & \phantom{0}+9.1 & \phantom{0}+4.5 & +0.7 & +1.4 & +1.6 & +2.0 \\
TPDS & +1.6 & +2.7 & \phantom{0}+5.4 & \phantom{0}+9.1 & +6.7 & +11.2 & +16.5 & +19.0 & +6.3 & +10.0 & +12.9 & +12.6 & +0.5 & +0.8 & +1.1 & +1.5 \\
\mbox{ProDe-V} & +6.2 & +9.7 & +12.9 & +14.6 & +1.0 & \phantom{0}+1.8 & \phantom{0}+3.2 & \phantom{0}+3.9 & +0.8 & \phantom{0}+1.7 & \phantom{0}+2.5 & \phantom{0}+2.0 & +0.1 & +0.2 & +0.4 & +0.5 \\
DIFO & +1.7 & +2.8 & \phantom{0}+3.4 & \phantom{0}+3.4 & +4.2 & \phantom{0}+5.2 & \phantom{0}+5.3 & \phantom{0}+4.9 & +4.1 & \phantom{0}+4.4 & \phantom{0}+3.2 & \phantom{0}+0.1 & +0.2 & +0.4 & +0.6 & +0.9 \\
DIFO++ & +1.4 & +2.2 & \phantom{0}+3.1 & \phantom{0}+4.0 & +4.0 & \phantom{0}+4.8 & \phantom{0}+4.8 & \phantom{0}+4.0 & +3.8 & \phantom{0}+4.0 & \phantom{0}+2.9 & \phantom{0}\textminus{}0.6 & +0.2 & +0.4 & +0.6 & +1.0 \\
\midrule
Mean & +2.2 & +3.7 & \phantom{0}+5.9 & \phantom{0}+8.5 & +4.6 & \phantom{0}+6.7 & \phantom{0}+8.6 & \phantom{0}+9.0 & +4.3 & \phantom{0}+5.9 & \phantom{0}+6.4 & \phantom{0}+4.4 & +0.3 & +0.6 & +0.8 & +1.2 \\
DIFO, complete target & \phantom{+}0.0 & \textminus{}0.1 & \phantom{0}\textminus{}0.3 & \phantom{0}\textminus{}1.9 & +0.5 & \phantom{0}+0.2 & \phantom{0}\textminus{}0.4 & \phantom{0}\textminus{}1.9 & \textminus{}0.2 & \phantom{0}\textminus{}1.1 & \phantom{0}\textminus{}2.8 & \phantom{0}\textminus{}6.2 & -- & -- & -- & -- \\
\midrule
\Method{} (ours), mean & \multicolumn{4}{c}{+11.6} & \multicolumn{4}{c}{+12.9} & \multicolumn{4}{c}{+10.1} & \multicolumn{4}{c}{+9.5} \\
\bottomrule
\end{tabular*}
\begin{tablenotes}[flushleft]\footnotesize\setlength{\labelsep}{0pt}\scriptspace=0pt
\item The second block gives the mean over the six hosts and the result on complete targets, where the ideal gain is zero. The complete \mbox{DomainNet-126} targets exclude the real domain (69{,}622 images); complete \mbox{VisDA-C} is not included.
\end{tablenotes}
\end{threeparttable}
\end{table*}
\subsection{How the constants were set}\label{sec:s-const}
All constants were set with a single host, DIFO, on the development targets. We scored each setting by the mean of its overall and its per-class gain, averaged over the 30 partial-set development targets and over copies of them that we resampled to an imbalance ratio of 10.

With VLM evidence the score hardly depends on small thresholds. It is 5.8, 5.7, 5.7, 5.6 and 5.5 points at $\theta=0.05$, 0.10, 0.15, 0.20 and 0.25, and it falls for larger values (5.0 at 0.35). We use $\theta=0.2$. At this value at most 29\% of the classes are flagged on the 12 complete Office-Home tasks and at least 37\% on the partial-set development targets, and the gate $g=1/3$ lies in the middle. For \mbox{\Method{}-H}, the cut at $0.2/\Keff$ has the best score (6.2) among all cuts from $0.05/\Keff$ to $0.5/\Keff$. Its gate at 0.75 lies between the values of $\Keff/K$ on complete targets, which are at least 0.85, and on partial-set development targets, which are at most 0.67. For the other tests in Main Table~\ref{tab:compare}, the same score gives a threshold of 0.6 for pooled evidence and 0.7 for host evidence. For votes we use a fifth of an average class, and for the frequencies of the VLM the cut $0.2/\Keff$ of \mbox{\Method{}-H}.

The development targets do not settle which test should judge existence. There, pooled evidence has the best score (7.1), ahead of the frequency cut of the host (6.2) and the VLM evidence (5.6). The cut on the frequencies of the VLM comes last with 0.9, because it deletes 4 present classes per target, and no other value brings it above 4.8. But the host on these targets was DIFO, a strong host that is itself guided by the VLM, so the results say little about hosts that leak more. We therefore also compare the tests on the three benchmarks. The VLM evidence is the only test that, on each of them, deletes at most 0.5 present classes per task and rejects at least three quarters of the absent ones (Main Table~\ref{tab:judge}). Because this selection uses the benchmarks, some runs were held out from it: \mbox{CoWA-JMDS} and TPDS on \mbox{DomainNet-126} and \mbox{VisDA-C}, two further seeds of DIFO++, and SHOT, \mbox{ProDe-V} and DIFO++ without the balance term on Office-Home. These runs test new hosts on targets that were used for the selection. New class sets are tested in \cref{sec:s-evidence}.

\subsection{Metrics and software}
Accuracy is the share of correctly classified target images. The per-class mean is the average recall of the present classes, and leakage is the share of predictions on absent classes. Benchmark means weight all tasks equally. The hosts run on Python 3.12 and PyTorch 2.8 with CUDA 12.8, while the correction only needs NumPy. The code, the image lists, the run scripts and the saved logits of all runs are available at \url{https://github.com/UTARSL1/LSPC}. The accuracies and gains of all our runs can be recomputed from them on a CPU. CLIP receives the same crops as the hosts, with the ImageNet normalisation of the host code instead of its own, so its logits may differ slightly from those of the original preprocessing.

\section{Confidence intervals and tests}\label{sec:stats}
To see how much the gains depend on the particular test images, we resampled every task 5{,}000 times. Each time we drew images within every class with replacement and scored the host and the corrected predictions on the same draw. The predictions themselves stayed fixed. The intervals therefore reflect the choice of test images, not the variation of training or of the estimated support. The 95\% percentile intervals of the mean gain are in \cref{tab:s-stats}. None of the 20 intervals for either metric includes zero, and the lowest bound is +3.3 points. The training seed matters about as much as the choice of images: over three seeds of DIFO++ on Office-Home the gain is $+4.01\pm0.19$.

A two-sided exact Wilcoxon signed-rank test over tasks gives $p=4.9\times10^{-4}$ for every host on Office-Home and $p=0.016$ on \mbox{DomainNet-126}. All 12 and all 7 tasks improve, and these are the smallest values that the test can return for so few tasks. The tasks are less independent than the test assumes, however. \Method{} decides from the target alone which classes exist, and the 21 partial-set tasks have only ten different targets (nine for the 20 complete tasks). A new benchmark would therefore tell us more than further runs on these targets.

\begin{figure*}[t]
\centering\includegraphics[width=\textwidth]{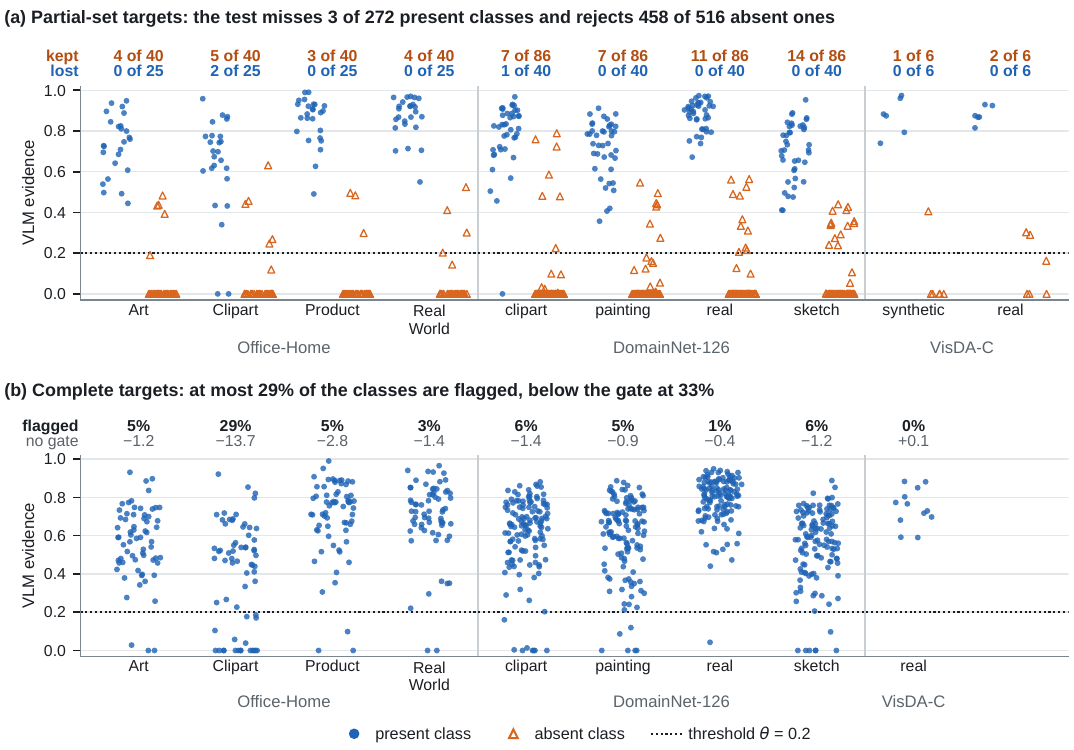}
\caption{\textbf{On the partial-set targets, one threshold keeps 269 of 272 present classes and rejects 458 of 516 absent ones.} Every marker is a class. Its height is the evidence that the unadapted VLM gives for the class, and its horizontal position within a target is random. (a) The ten partial-set targets. The numbers above the plot count the absent classes that are kept and the present classes that are lost. (b) The nine complete targets, where every class is present. Above the plot are the share of flagged classes and the change in the accuracy of DIFO (points) if \Method{} corrected without the gate. The gate opens only if at least one third of the classes is flagged.}
\label{fig:s-evidence}
\end{figure*}
\section{LAME with other neighbourhood sizes}\label{sec:lame}
LAME~\cite{boudiaf2022lame} looks for soft labels that stay close to the posteriors of the model and agree among nearest neighbours. We solve it on the whole target with its $k$-nearest-neighbour affinity, which we compute from the cosine similarity of logit vectors because the saved outputs do not contain features.

The released code uses an RBF affinity on backbone features by default, which we have not tested. We use its $k$-nearest-neighbour option on logits, with at most 100 iterations. Our LAME results are therefore those of a variant and may differ from those of the default. The main paper reports $k=5$, the default of this option, and $k=40$, which has the best overall accuracy on the test labels. \Cref{tab:s-lame} has the full range for every host and benchmark. On Office-Home, where every present class has many images, larger neighbourhoods help, and with $k=40$ LAME is about as good as \Method{} for the three VLM-guided hosts. On \mbox{DomainNet-126} more smoothing does harm: between $k=20$ and $k=40$ the per-class gain falls for all six hosts. On complete targets the per-class accuracy falls as well, by up to 6.2 points, although no class is missing there. A good $k$ depends on whether classes are missing and on how rare the present ones are, and a user of an unlabelled target knows neither.

\section{Additional results}\label{sec:results}
\subsection{\mbox{DomainNet-126} and \mbox{VisDA-C} by task}\label{sec:s-bytask}
Main Table~\ref{tab:oh} lists the Office-Home results task by task, and \cref{tab:s-dn} does the same for the other two benchmarks. A task is written as source$\to$target. The domains of \mbox{DomainNet-126} are clipart (C), painting (P), real (R) and sketch (S); those of \mbox{VisDA-C} are synthetic (S) and real (R). $\Lambda$ is the leakage, the share of predictions that fall on absent classes. Every host gains on each of the nine tasks, and its mean leakage falls by more than half on both benchmarks. The weaker hosts gain most, so the methods lie closer together after the correction.
\begin{table*}[t]
\centering\footnotesize\setlength{\tabcolsep}{4.2pt}
\caption{\textbf{\Method{} improves every host on every \mbox{DomainNet-126} and \mbox{VisDA-C} task and cuts its leakage by more than half.}\\ Accuracy (\%) and leakage $\Lambda$ (\% of predictions on absent classes) on the nine partial-set tasks}
\label{tab:s-dn}
\begin{threeparttable}
\begin{tabular*}{\textwidth}{@{\extracolsep{\fill}}l ccccccc ccc c ccc c@{}}
\toprule
& \multicolumn{10}{c}{\mbox{DomainNet-126}} && \multicolumn{4}{c}{\mbox{VisDA-C}} \\
\cmidrule(lr){2-11}\cmidrule(l){13-16}
Method & C$\to$S & P$\to$C & P$\to$R & R$\to$C & R$\to$P & R$\to$S & S$\to$P & Mean & Mean\textsubscript{pc} & $\Lambda$ && S$\to$R & R$\to$S & Mean & $\Lambda$ \\
\midrule
SHOT & 53.8 & 49.8 & 53.7 & 55.3 & 55.4 & 50.8 & 46.7 & 52.2 & 55.4 & 42.6 &  & 54.4 & 58.3 & 56.3 & 42.6 \\
\mbox{CoWA-JMDS} & 50.8 & 50.9 & 60.9 & 62.0 & 55.8 & 52.6 & 46.6 & 54.2 & 55.2 & 37.8 &  & 54.3 & 55.6 & 55.0 & 40.6 \\
TPDS & 44.6 & 42.3 & 40.4 & 43.7 & 43.1 & 41.0 & 38.1 & 41.9 & 46.8 & 53.1 &  & 70.1 & 76.9 & 73.5 & 26.5 \\
\mbox{ProDe-V} & 76.4 & 80.0 & 81.0 & 80.5 & 73.3 & 77.2 & 73.7 & 77.5 & 77.8 & 19.2 &  & 69.0 & 62.8 & 65.9 & 44.2 \\
DIFO & 70.6 & 75.2 & 85.0 & 79.7 & 72.6 & 74.7 & 66.8 & 75.0 & 73.0 & 19.2 &  & 86.6 & 77.8 & 82.2 & 22.3 \\
DIFO++ & 72.5 & 75.6 & 85.4 & 79.9 & 73.0 & 76.2 & 67.1 & 75.7 & 73.8 & 18.4 &  & 88.8 & 83.4 & 86.1 & 17.9 \\
DIFO++ $\oplus$ VLM & 79.2 & 82.8 & 91.4 & 84.2 & 77.1 & 81.2 & 75.6 & 81.6 & 81.1 & 14.2 &  & 90.0 & 84.9 & 87.5 & 16.2 \\
\midrule
SHOT + \Method{} (ours) & 71.6 & 74.0 & 76.2 & 72.8 & 71.1 & 64.6 & 65.9 & 70.9 & 70.4 & 11.8 &  & 63.9 & 71.5 & 67.7 & 16.7 \\
\mbox{CoWA-JMDS} + \Method{} (ours) & 63.0 & 71.0 & 77.3 & 73.7 & 68.6 & 63.8 & 62.7 & 68.6 & 65.8 & \phantom{0}7.4 &  & 63.4 & 71.6 & 67.5 & 10.2 \\
TPDS + \Method{} (ours) & 64.8 & 69.6 & 71.8 & 67.6 & 66.1 & 60.0 & 63.3 & 66.2 & 67.7 & 14.9 &  & 75.8 & 83.9 & 79.8 & 11.4 \\
\mbox{ProDe-V} + \Method{} (ours) & 82.6 & 87.7 & 88.0 & 87.0 & 80.9 & 82.9 & 81.2 & 84.3 & 83.5 & \phantom{0}7.1 &  & 78.4 & 81.1 & 79.7 & 13.3 \\
DIFO + \Method{} (ours) & 80.9 & 84.4 & 87.9 & 85.7 & 77.7 & 81.6 & 75.4 & 81.9 & 77.8 & \phantom{0}5.3 &  & 91.9 & 86.7 & 89.3 & \phantom{0}9.4 \\
DIFO++ + \Method{} (ours) & 80.9 & 84.8 & 87.5 & 85.9 & 77.7 & 82.3 & 75.4 & 82.1 & 77.7 & \phantom{0}5.1 &  & 93.3 & 90.2 & 91.7 & \phantom{0}5.8 \\
DIFO++ $\oplus$ VLM + \Method{} (ours) & 85.9 & 89.1 & 92.8 & 89.1 & 81.7 & 86.9 & 81.6 & 86.7 & 83.0 & \phantom{0}4.4 &  & 95.3 & 90.7 & 93.0 & \phantom{0}4.5 \\
\bottomrule
\end{tabular*}
\begin{tablenotes}[flushleft]\footnotesize\setlength{\labelsep}{0pt}\scriptspace=0pt
\item 40 of 126 classes are present on \mbox{DomainNet-126} (C: clipart, P: painting, R: real, S: sketch) and 6 of 12 on \mbox{VisDA-C} (S: synthetic, R: real). Mean\textsubscript{pc} and all \mbox{VisDA-C} values are per-class means, the others overall accuracy. $\oplus$\,VLM: pooled with zero-shot CLIP.
\end{tablenotes}
\end{threeparttable}
\end{table*}
\subsection{The evidence of every class}\label{sec:s-evidence}
\begin{table}[t]
\centering\footnotesize\setlength{\tabcolsep}{2.6pt}
\caption{\textbf{\Method{} also helps most hosts that know of missing classes.}\\ Accuracy (\%) and gain (points), balance term off}
\label{tab:s-off}
\begin{threeparttable}
\begin{tabular*}{\columnwidth}{@{\extracolsep{\fill}}lcccccccc@{}}
\toprule
Host & Alone & $\Lambda$ & +H & +L & $\Delta$ & $\Delta$\textsubscript{pc} & Impr. & Worst \\
\midrule
\multicolumn{9}{@{}l}{\emph{Office-Home}} \\
SHOT & 70.4 & 21.6 & 72.8 & 78.0 & +7.6 & +7.5 & 12/12 & +2.7 \\
\mbox{ProDe-V} & 84.8 & \phantom{0}9.6 & 87.6 & 87.0 & +2.1 & +2.5 & 11/12 & \textminus{}1.1 \\
DIFO & 89.0 & \phantom{0}4.9 & 89.7 & 89.4 & +0.4 & +0.5 & 10/12 & \textminus{}1.4 \\
DIFO++ & 90.4 & \phantom{0}4.0 & 91.4 & 90.1 & \textminus{}0.3 & \textminus{}0.1 & 9/12 & \textminus{}4.2 \\
Source only & 62.7 & 23.4 & 64.6 & 68.1 & +5.4 & +4.9 & 11/12 & \textminus{}5.4 \\
\addlinespace[2.5pt]
\multicolumn{9}{@{}l}{\emph{\mbox{DomainNet-126}}} \\
SHOT & 65.9 & 25.9 & 67.7 & 74.4 & +8.5 & +5.5 & 7/7 & +4.9 \\
DIFO & 79.2 & 12.7 & 79.6 & 82.5 & +3.3 & +0.9 & 7/7 & +0.1 \\
DIFO++ & 79.6 & 12.2 & 80.1 & 82.8 & +3.2 & +0.8 & 7/7 & +0.1 \\
Source only & 53.0 & 37.3 & 50.6 & 62.2 & +9.2 & +5.4 & 7/7 & +5.4 \\
\addlinespace[2.5pt]
\multicolumn{9}{@{}l}{\emph{\mbox{VisDA-C}}} \\
SHOT & 65.9 & 29.5 & 66.1 & 73.4 & +7.5 & +6.1 & 2/2 & +5.5 \\
\mbox{ProDe-V} & 62.5 & 36.7 & 62.5 & 72.3 & +9.8 & +8.0 & 2/2 & +4.7 \\
DIFO & 84.8 & 13.8 & 85.5 & 87.4 & +2.6 & +2.8 & 2/2 & +1.3 \\
DIFO++ & 87.9 & 10.3 & 89.2 & 90.8 & +2.9 & +2.2 & 2/2 & +1.3 \\
Source only & 51.3 & 36.4 & 45.5 & 59.7 & +8.4 & +6.4 & 1/2 & \textminus{}5.0 \\
\bottomrule
\end{tabular*}
\begin{tablenotes}[flushleft]\footnotesize\setlength{\labelsep}{0pt}\scriptspace=0pt
\item SHOT, \mbox{ProDe-V}, DIFO and DIFO++ ran without their balance term; source only is the source model without adaptation. The columns Alone, +H and +L give the overall accuracy of the host, with \mbox{\Method{}-H} (ours) and with \Method{} (ours). $\Lambda$ is the leakage of the host (\%). $\Delta$ and $\Delta$\textsubscript{pc} are the overall and per-class gains of \Method{}. Impr.\ counts the improved tasks, and Worst is the smallest gain on a task.
\end{tablenotes}
\end{threeparttable}
\end{table}
Main Fig.~\ref{fig:motivation}(b) shows the evidence test on one task, and \cref{fig:s-evidence} shows it on all 19 targets. Three of the 272 present classes in the partial-set targets fall below the threshold: \emph{Clipboards} and \emph{Computer} in Office-Home Clipart, and one class in \mbox{DomainNet-126} clipart. Their evidence is practically zero, so a lower threshold would not bring them back. This does not mean that CLIP fails on all their images. CLIP alone labels 12 of 40, 18 of 99 and 16 of 48 of these images correctly, but EM drives the prior of these classes to zero. With a uniform prior in Main~(\ref{eq:resp}) their evidence is 0.24 to 0.29. That choice is worse overall: it keeps 16 instead of 4 absent classes per Office-Home target and 32 instead of 10 on \mbox{DomainNet-126}, and the gate stays closed on four of the ten targets. In the other direction, the test rejects 458 of the 516 absent classes, most of them with zero evidence. The leakage that remains after the correction (Main Fig.~\ref{fig:when}(a)) falls on the 58 that pass.

In the nine complete targets nothing is absent, so every class below the threshold is an error of the test. The test flags 49 of 776 classes in this way, 19 of them in Office-Home Clipart, and this is why the method has a gate. The flagged share stays below one third on every target, and no prediction is changed. Had we corrected anyway, DIFO would have lost 13.7 points on Office-Home Clipart and up to 2.8 points on seven of the other eight targets. The natural long tails of \mbox{DomainNet-126} do not confuse the test. In three of the four \mbox{DomainNet-126} domains the smallest class has 2 to 13 images and the largest several hundred, and still at most 6\% of the classes are flagged. The entropy-based gate of \mbox{\Method{}-H} opens by mistake on two of the seven tasks: with DIFO, $\Keff/K$ drops to 0.74 on clipart$\to$sketch and 0.70 on sketch$\to$painting, below its limit of 0.75.

\emph{New class sets.} The first 40 classes of \mbox{DomainNet-126} played a part in choosing the VLM as the judge. The VLM stays frozen, so the test can be repeated exactly on other class sets by selecting images from the complete targets. With all constants unchanged, we drew 100 random class sets per domain and size. With 40 of 126 classes present, the test deletes 0.7 present classes on average (at most 5) and keeps 8.1 of the 86 absent ones, and the gate always opens. For the original sets these numbers are 0.3 and 9.8, averaged over the four domains. With 63 classes present it deletes 1.5 (at most 6) and keeps 6.7 of 63, and the gate again always opens. When exactly a third of the classes is missing, a few absent classes pass the test, so the gate opens for only 22\% of the sets and the host is mostly returned unchanged. With a quarter missing it never opens. The sets are new, but the images and domains are not, and no host was adapted to these sets.

\subsection{Frequencies from the VLM}\label{sec:s-vprior}
\begin{table}[t]
\centering\footnotesize\setlength{\tabcolsep}{3pt}
\caption{\textbf{The frequencies of the VLM are better for every host without a VLM; for VLM-guided hosts the two sources are about equal.}\\ Gain (points) with frequencies from the host (\Method{}) and from the VLM (\mbox{\Method{}-V})}
\label{tab:s-vprior}
\begin{threeparttable}
\begin{tabular*}{\columnwidth}{@{\extracolsep{\fill}}lccccccc@{}}
\toprule
& \multicolumn{2}{c}{Office-Home} & \multicolumn{2}{c}{\mbox{DomainNet-126}} & \multicolumn{2}{c}{\mbox{VisDA-C}} & V better \\
\cmidrule(lr){2-3}\cmidrule(lr){4-5}\cmidrule(lr){6-7}
Host & \Method{} & -V & \Method{} & -V & \Method{} & -V & (of 21) \\
\midrule
SHOT & +15.3 & +16.2 & +18.7 & +20.9 & +11.4 & +13.7 & 21 \\
\mbox{CoWA-JMDS} & +13.9 & +15.2 & +14.3 & +16.8 & +12.5 & +18.0 & 21 \\
TPDS & +18.6 & +20.0 & +24.3 & +28.8 & \phantom{0}+6.3 & \phantom{0}+7.5 & 21 \\
\mbox{ProDe-V} & +14.2 & +14.4 & \phantom{0}+6.9 & \phantom{0}+7.1 & +13.8 & +15.0 & 15 \\
DIFO & \phantom{0}+3.6 & \phantom{0}+3.5 & \phantom{0}+7.0 & \phantom{0}+7.1 & \phantom{0}+7.0 & \phantom{0}+7.6 & \phantom{0}9 \\
DIFO++ & \phantom{0}+4.0 & \phantom{0}+3.9 & \phantom{0}+6.4 & \phantom{0}+6.6 & \phantom{0}+5.7 & \phantom{0}+6.0 & \phantom{0}7 \\
\midrule
Mean & +11.6 & +12.2 & +12.9 & +14.5 & \phantom{0}+9.5 & +11.3 & 94/126 \\
\bottomrule
\end{tabular*}
\begin{tablenotes}[flushleft]\footnotesize\setlength{\labelsep}{0pt}\scriptspace=0pt
\item Both variants (ours) use the same classes, the same gate and the predictions of the host. Overall accuracy; per-class mean on \mbox{VisDA-C}. V better: tasks on which \mbox{\Method{}-V} has the higher overall accuracy.
\end{tablenotes}
\end{threeparttable}
\end{table}
\Method{} takes the frequencies of the existing classes from the host. \Cref{tab:s-vprior} replaces them by the EM prior of the VLM on the same classes. The VLM is the better source for SHOT, \mbox{CoWA-JMDS} and TPDS on every task. The frequencies of these hosts are further from the truth: the $\ell_1$ distance between their estimated and the true prior is 0.33 on average, against 0.25 for the VLM. For the three VLM-guided hosts the distance is 0.19, and neither source is clearly better. On the 30 development targets, which were adapted with DIFO, the frequencies of the host gain 7.2 points and those of the VLM 6.9. \Method{} therefore uses the frequencies of the host, although \cref{tab:s-vprior} favours those of the VLM for the hosts without one. A user whose host was adapted without a VLM should prefer \mbox{\Method{}-V}.

\subsection{Hosts that know that classes are missing}\label{sec:s-informed}
Users who know that classes are missing can switch off the balance term. The leakage of the host then falls by 17 to 64\% but does not vanish. \Method{} still improves the mean accuracy of every such host on every benchmark with a single exception, DIFO++ on Office-Home ($-0.3$, \cref{tab:s-off}). The losses there all come from Clipart, the target on which CLIP is least accurate. DIFO++ loses 1.0, 3.1 and 4.2 points on Art$\to$Clipart, Product$\to$Clipart and Real World$\to$Clipart and gains on the other nine tasks. For informed VLM-guided hosts on Office-Home we would therefore use \mbox{\Method{}-H}, which is better by 0.3 to 1.2 points. We also corrected source models that had not been adapted at all. This helps on average on every benchmark, but less reliably, because such models are further from Main Assumption~\ref{ass:calib}.

Three of the hosts come with partial-set procedures of their own, which do more than switch the term off. In our Office-Home runs, SHOT with cluster pruning reaches 75.6\% and TPDS with its threshold 69.4\%. The procedure of \mbox{CoWA-JMDS} drops classes with a low estimated count, but the official code does not include this step. Our implementation from the paper reaches 60.8\%, far below the published 83.2\%, so we draw no conclusion from it. \Method{}, applied to the uninformed runs of the same three hosts, reaches 75.2, 75.5 and 73.2\%. Without being told that classes are missing, it thus comes within half a point of SHOT with pruning and is 6 points better than TPDS with its threshold.

\subsection{Sensitivity to the threshold}
\begin{table*}[t]
\centering\footnotesize\setlength{\tabcolsep}{5pt}
\caption{\textbf{\Method{} gains at every threshold $\theta$, whereas the gate works on all benchmarks only for $\theta$ from 0.2 to 0.25.}\\ Mean gain (points) and share of flagged classes (\%) for nine thresholds}
\label{tab:s-theta}
\begin{threeparttable}
\begin{tabular*}{\textwidth}{@{\extracolsep{\fill}}c ccc ccc ccc ccc@{}}
\toprule
& \multicolumn{3}{c}{Office-Home} & \multicolumn{3}{c}{\mbox{DomainNet-126}} & \multicolumn{3}{c}{\mbox{VisDA-C}} & \multicolumn{3}{c}{Largest flagged share, complete} \\
\cmidrule(lr){2-4}\cmidrule(lr){5-7}\cmidrule(lr){8-10}\cmidrule(l){11-13}
$\theta$ & Overall & Per class & Flagged & Overall & Per class & Flagged & Overall & Per class & Flagged & Office-Home & DomainNet & \mbox{VisDA-C} \\
\midrule
0.05 & +8.9 & +8.5 & 54 & \phantom{0}+9.4 & +7.0 & 56 & +10.5 & \phantom{0}+8.8 & 25 & 22 & \phantom{0}6 & 0 \\
0.10 & +8.9 & +8.5 & 54 & \phantom{0}+9.5 & +7.2 & 56 & +10.5 & \phantom{0}+8.8 & 25 & 23 & \phantom{0}6 & 0 \\
0.15 & +9.1 & +8.8 & 54 & \phantom{0}+9.6 & +7.3 & 57 & +10.5 & \phantom{0}+8.8 & 25 & 25 & \phantom{0}6 & 0 \\
\textbf{0.20} & +9.3 & +8.9 & 55 & \phantom{0}+9.7 & +7.4 & 57 & +11.4 & \phantom{0}+9.5 & 33 & 29 & \phantom{0}6 & 0 \\
0.25 & +9.6 & +9.3 & 55 & +10.1 & +7.7 & 59 & +11.4 & \phantom{0}+9.5 & 33 & 31 & \phantom{0}8 & 0 \\
0.30 & +9.8 & +9.5 & 55 & +10.3 & +7.9 & 60 & +12.4 & +10.8 & 42 & 34 & 11 & 0 \\
0.35 & +9.7 & +9.3 & 55 & +10.5 & +8.2 & 63 & +14.4 & +12.2 & 42 & 35 & 13 & 0 \\
0.40 & +9.8 & +9.4 & 57 & +10.6 & +8.0 & 64 & +14.4 & +12.2 & 42 & 37 & 18 & 0 \\
0.50 & +8.5 & +7.0 & 60 & +11.3 & +6.5 & 66 & +16.6 & +14.2 & 50 & 54 & 32 & 0 \\
\bottomrule
\end{tabular*}
\begin{tablenotes}[flushleft]\footnotesize\setlength{\labelsep}{0pt}\scriptspace=0pt
\item Overall and per-class gain of SHOT, \mbox{ProDe-V}, DIFO and DIFO++ if \Method{} always corrects. Flagged is the share of classes that fail the test: the smallest over the partial-set targets and, on the right, the largest over the complete targets. A gate at one third works if it lies between the two. Our setting is in bold.
\end{tablenotes}
\end{threeparttable}
\end{table*}
The threshold $\theta$ decides which classes are kept and thereby also whether the gate opens. The gain and the gate react to it differently (\cref{tab:s-theta}). The gain is not very sensitive. Between 0.05 and 0.4 it varies by less than one point on Office-Home and by 1.2 points on \mbox{DomainNet-126}, and on \mbox{VisDA-C} a higher threshold would have been even better. The gate needs more care. On \mbox{DomainNet-126} every $\theta$ in the table leaves at least 34 points between the flagged shares of partial-set and complete targets, but over all benchmarks a gate at one third separates the two only for $\theta$ between 0.2 and 0.25. Two cases cause this: Clipart, where many classes fail the test, and \mbox{VisDA-C}, where one class changes the share by 8 points because there are only 12. On a new benchmark we would keep $\theta$ and look at the flagged share. If it is close to one third, the gate should be treated with caution: the target may have few classes, or the VLM may know the domain poorly.

\subsection{Long-tailed targets}
\begin{table*}[t]
\centering\footnotesize\setlength{\tabcolsep}{7pt}
\caption{\textbf{For DIFO and DIFO++, the frequency cut lowers per-class accuracy at ratios of 20 and above, the evidence test only at 50 and above.}\\ Accuracy (\%) and gain (points) on Office-Home, resampled to seven nominal ratios of largest to smallest class}
\label{tab:s-lt}\renewcommand{\arraystretch}{1.1}
\begin{threeparttable}
\begin{tabular*}{\textwidth}{@{\extracolsep{\fill}}lcccccccccc@{}}
\toprule
& & \multicolumn{2}{c}{Host (\%)} & \multicolumn{2}{c}{\mbox{\Method{}-H} gain} & \multicolumn{2}{c}{\Method{} gain} & Classes & \multicolumn{2}{c}{Corrected (of 36)} \\
\cmidrule(lr){3-4}\cmidrule(lr){5-6}\cmidrule(lr){7-8}\cmidrule(l){10-11}
Host & Ratio & all & pc & all & pc & all & pc & lost & \mbox{\Method{}-H} & \Method{} \\
\midrule
DIFO & \phantom{00}1 & 84.0 & 83.4 & \phantom{0}+4.5 & \phantom{0}+4.5 & \phantom{0}+3.8 & \phantom{0}+3.8 & 0.5 & 36 & 36 \\
 & \phantom{00}2 & 83.4 & 83.6 & \phantom{0}+4.3 & \phantom{0}+4.2 & \phantom{0}+3.7 & \phantom{0}+3.5 & 0.5 & 36 & 36 \\
 & \phantom{00}5 & 83.7 & 83.5 & \phantom{0}+4.4 & \phantom{0}+4.1 & \phantom{0}+4.2 & \phantom{0}+3.7 & 0.6 & 36 & 36 \\
 & \phantom{0}10 & 83.8 & 83.8 & \phantom{0}+3.4 & \phantom{0}+1.1 & \phantom{0}+4.1 & \phantom{0}+2.1 & 1.1 & 36 & 36 \\
 & \phantom{0}20 & 83.2 & 84.2 & \phantom{0}+3.0 & \phantom{0}\textminus{}7.9 & \phantom{0}+4.8 & \phantom{0}+0.9 & 1.5 & 36 & 36 \\
 & \phantom{0}50 & 82.8 & 83.1 & \phantom{0}+0.6 & \textminus{}22.9 & \phantom{0}+3.9 & \phantom{0}\textminus{}3.4 & 3.0 & 36 & 36 \\
 & 100 & 83.9 & 82.3 & \phantom{0}+1.4 & \textminus{}28.4 & \phantom{0}+4.6 & \phantom{0}\textminus{}4.4 & 3.8 & 36 & 36 \\
\addlinespace[2pt]
DIFO++ & \phantom{00}1 & 84.7 & 84.1 & \phantom{0}+4.4 & \phantom{0}+4.4 & \phantom{0}+3.9 & \phantom{0}+3.8 & 0.5 & 36 & 36 \\
 & \phantom{00}2 & 84.4 & 84.6 & \phantom{0}+4.2 & \phantom{0}+4.0 & \phantom{0}+3.7 & \phantom{0}+3.4 & 0.5 & 36 & 36 \\
 & \phantom{00}5 & 84.0 & 84.1 & \phantom{0}+4.5 & \phantom{0}+4.1 & \phantom{0}+4.3 & \phantom{0}+3.6 & 0.6 & 36 & 36 \\
 & \phantom{0}10 & 84.9 & 84.9 & \phantom{0}+3.0 & \phantom{0}+1.0 & \phantom{0}+3.5 & \phantom{0}+1.9 & 1.1 & 36 & 36 \\
 & \phantom{0}20 & 83.7 & 84.8 & \phantom{0}+3.3 & \phantom{0}\textminus{}7.7 & \phantom{0}+5.3 & \phantom{0}+1.3 & 1.5 & 36 & 36 \\
 & \phantom{0}50 & 83.9 & 83.6 & \phantom{0}+0.9 & \textminus{}22.2 & \phantom{0}+3.9 & \phantom{0}\textminus{}3.3 & 3.0 & 36 & 36 \\
 & 100 & 84.2 & 83.7 & \phantom{0}+1.6 & \textminus{}29.3 & \phantom{0}+5.2 & \phantom{0}\textminus{}5.5 & 3.8 & 36 & 36 \\
\addlinespace[2pt]
\mbox{ProDe-V} & \phantom{00}1 & 71.7 & 71.5 & +10.6 & +10.3 & +13.7 & +13.4 & 0.5 & 36 & 36 \\
 & \phantom{00}2 & 71.6 & 72.0 & \phantom{0}+9.8 & \phantom{0}+9.5 & +13.6 & +13.1 & 0.5 & 36 & 36 \\
 & \phantom{00}5 & 72.2 & 71.5 & \phantom{0}+9.3 & \phantom{0}+9.5 & +13.3 & +13.3 & 0.6 & 36 & 36 \\
 & \phantom{0}10 & 72.3 & 72.3 & \phantom{0}+8.7 & \phantom{0}+6.8 & +13.6 & +12.0 & 1.1 & 36 & 36 \\
 & \phantom{0}20 & 70.9 & 71.9 & \phantom{0}+9.1 & \phantom{0}+3.6 & +14.9 & +11.3 & 1.5 & 36 & 36 \\
 & \phantom{0}50 & 72.3 & 71.8 & \phantom{0}+6.4 & \textminus{}11.9 & +12.4 & \phantom{0}+6.4 & 3.0 & 36 & 36 \\
 & 100 & 72.2 & 72.1 & \phantom{0}+6.6 & \textminus{}19.4 & +14.6 & \phantom{0}+4.5 & 3.8 & 36 & 36 \\
\addlinespace[2pt]
DIFO, complete & \phantom{00}1 & 82.5 & 82.3 & \phantom{+}\phantom{0}0.0 & \phantom{+}\phantom{0}0.0 & \phantom{+}\phantom{0}0.0 & \phantom{+}\phantom{0}0.0 & 0.0 & \phantom{0}0 & \phantom{0}0 \\
 & \phantom{00}2 & 82.5 & 82.5 & \phantom{+}\phantom{0}0.0 & \phantom{+}\phantom{0}0.0 & \phantom{+}\phantom{0}0.0 & \phantom{+}\phantom{0}0.0 & 0.0 & \phantom{0}0 & \phantom{0}0 \\
 & \phantom{00}5 & 81.2 & 82.0 & \phantom{+}\phantom{0}0.0 & \phantom{+}\phantom{0}0.0 & \phantom{+}\phantom{0}0.0 & \phantom{+}\phantom{0}0.0 & 0.0 & \phantom{0}0 & \phantom{0}0 \\
 & \phantom{0}10 & 82.8 & 82.3 & \phantom{+}\phantom{0}0.0 & \phantom{+}\phantom{0}0.0 & \phantom{+}\phantom{0}0.0 & \phantom{+}\phantom{0}0.0 & 0.0 & \phantom{0}0 & \phantom{0}0 \\
 & \phantom{0}20 & 81.1 & 81.9 & \phantom{0}\textminus{}1.1 & \phantom{0}\textminus{}6.9 & \phantom{0}\textminus{}1.1 & \phantom{0}\textminus{}1.6 & 1.8 & 19 & \phantom{0}3 \\
 & \phantom{0}50 & 81.2 & 82.6 & \phantom{0}\textminus{}2.5 & \textminus{}21.4 & \phantom{0}\textminus{}2.2 & \phantom{0}\textminus{}5.2 & 6.4 & 36 & \phantom{0}9 \\
 & 100 & 82.4 & 83.8 & \phantom{0}\textminus{}2.8 & \textminus{}25.7 & \phantom{0}\textminus{}1.8 & \phantom{0}\textminus{}5.7 & 6.1 & 36 & \phantom{0}9 \\
\bottomrule
\end{tabular*}
\begin{tablenotes}[flushleft]\footnotesize\setlength{\labelsep}{0pt}\scriptspace=0pt
\item Mean over 12 tasks with three draws each. Ratio: nominal size of the largest over the smallest class. The columns all and pc give the overall and per-class accuracy of the host and the gains of our two variants \mbox{\Method{}-H} (frequency cut) and \Method{} (evidence test). Classes lost: present classes per target that \Method{} deletes. The last two columns count the targets on which the gate opens, which should be all 36 for partial-set targets and none for complete ones.
\end{tablenotes}
\end{threeparttable}
\end{table*}
\begin{table*}[t]
\begin{minipage}[t]{\columnwidth}
\centering\footnotesize\setlength{\tabcolsep}{2.1pt}
\caption{\textbf{With 20 images per present class, the overall gain is within one point of its value on the full target.}\\ Gain (points) if the evidence uses only part of the target}
\label{tab:s-size}
\begin{threeparttable}
\begin{tabular*}{\linewidth}{@{\extracolsep{\fill}}c ccc ccc ccc@{}}
\toprule
Images per & \multicolumn{3}{c}{Office-Home} & \multicolumn{3}{c}{\mbox{DomainNet-126}} & \multicolumn{3}{c}{\mbox{VisDA-C}} \\
\cmidrule(lr){2-4}\cmidrule(lr){5-7}\cmidrule(l){8-10}
present class & all & pc & Del. & all & pc & Del. & all & pc & Del. \\
\midrule
1 & \textminus{}28.0 & \textminus{}33.0 & 46 & \textminus{}21.5 & \textminus{}31.3 & 53 & \textminus{}25.6 & \textminus{}31.0 & 43 \\
2 & \textminus{}12.6 & \textminus{}17.1 & 28 & \phantom{0}\textminus{}6.1 & \textminus{}15.3 & 32 & \phantom{0}\textminus{}0.3 & \phantom{0}\textminus{}6.6 & 18 \\
5 & \phantom{0}+0.1 & \phantom{0}\textminus{}1.8 & 11 & \phantom{0}+3.4 & \phantom{0}\textminus{}3.2 & 15 & \phantom{0}+7.6 & \phantom{0}+5.1 & \phantom{0}3 \\
10 & \phantom{0}+2.8 & \phantom{0}+2.3 & \phantom{0}5 & \phantom{0}+5.8 & \phantom{0}+0.7 & 10 & \phantom{0}+6.9 & \phantom{0}+5.8 & \phantom{0}0 \\
20 & \phantom{0}+3.5 & \phantom{0}+3.3 & \phantom{0}4 & \phantom{0}+6.6 & \phantom{0}+3.2 & \phantom{0}4 & \phantom{0}+7.0 & \phantom{0}+5.5 & \phantom{0}0 \\
40 & \phantom{0}+3.8 & \phantom{0}+3.9 & \phantom{0}2 & \phantom{0}+6.8 & \phantom{0}+4.0 & \phantom{0}2 & \phantom{0}+8.1 & \phantom{0}+6.4 & \phantom{0}0 \\
80 & -- & -- & -- & \phantom{0}+6.6 & \phantom{0}+4.1 & \phantom{0}2 & \phantom{0}+7.4 & \phantom{0}+6.0 & \phantom{0}0 \\
160 & -- & -- & -- & -- & -- & -- & \phantom{0}+8.2 & \phantom{0}+6.5 & \phantom{0}0 \\
all & \phantom{0}+3.8 & \phantom{0}+3.9 & \phantom{0}2 & \phantom{0}+6.7 & \phantom{0}+4.3 & \phantom{0}1 & \phantom{0}+7.9 & \phantom{0}+6.4 & \phantom{0}0 \\
\bottomrule
\end{tabular*}
\begin{tablenotes}[flushleft]\footnotesize\setlength{\labelsep}{0pt}\scriptspace=0pt
\item Mean of DIFO and DIFO++. all: overall accuracy; pc: per-class mean; Del.: share of present classes that are deleted (\%).
\end{tablenotes}
\end{threeparttable}
\end{minipage}\hfill
\begin{minipage}[t]{\columnwidth}
\centering\footnotesize\setlength{\tabcolsep}{2.4pt}
\caption{\textbf{The gain shrinks as more classes are present and is close to zero with 40 of the 65.}\\ DIFO on Office-Home development targets}
\label{tab:s-kt}
\begin{threeparttable}
\begin{tabular*}{\linewidth}{@{\extracolsep{\fill}}ccccccccc@{}}
\toprule
$\KT$ & Host & +H & +L & Pc & Worst & Lost & Kept & Flagged \\
\midrule
10 & 64.7 & +14.8 & +17.9 & +17.1 & +11.8 & 0.0 & 4.3 & 77--80 \\
15 & 70.9 & +11.2 & +12.2 & +11.2 & \phantom{0}+7.3 & 0.0 & 5.0 & 68--71 \\
25 & 76.9 & \phantom{0}+6.3 & \phantom{0}+5.2 & \phantom{0}+4.2 & \phantom{0}+1.4 & 1.3 & 4.3 & 55--58 \\
35 & 79.2 & \phantom{0}+3.0 & \phantom{0}+0.8 & \phantom{0}\textminus{}0.6 & \phantom{0}\textminus{}3.1 & 3.3 & 3.0 & 42--54 \\
40 & 80.7 & \phantom{0}+1.9 & \phantom{0}\textminus{}0.2 & \phantom{0}\textminus{}1.0 & \phantom{0}\textminus{}4.6 & 3.3 & 2.0 & 37--48 \\
\bottomrule
\end{tabular*}
\begin{tablenotes}[flushleft]\footnotesize\setlength{\labelsep}{0pt}\scriptspace=0pt
\item Six tasks per row. $\KT$: number of present classes. Host: its overall accuracy (\%). +H and +L: overall gains (points) of \mbox{\Method{}-H} and \Method{} (both ours). For \Method{} we also give the per-class gain (Pc), the smallest gain on a task (Worst), the present classes lost and absent classes kept per task, and the range of the flagged share (\%).
\end{tablenotes}
\end{threeparttable}
\end{minipage}
\end{table*}
We resampled the Office-Home targets so that their class sizes decay exponentially, with a nominal ratio between the largest and the smallest class. Because some classes have too few images and counts are rounded, the realised ratio differs. On partial-set targets, a nominal ratio of 1 gives 1.8 on average (at most 3.9), a ratio of 50 gives 34 to 69, and a ratio of 100 gives only 54 on average. Main Fig.~\ref{fig:analysis}(d) plots the results for DIFO and DIFO++, and \cref{tab:s-lt} adds \mbox{ProDe-V} and the complete targets.

On partial-set targets \Method{} raises the overall accuracy at every ratio. Per class, DIFO and DIFO++ gain up to a ratio of 20 and lose from 50 on, when the smallest classes are down to one or two images and three present classes per target go undetected. \mbox{\Method{}-H} fails much earlier. Its frequency cut costs the two hosts almost 8 points per class at a ratio of 20 and more than 28 at 100. \mbox{ProDe-V} leaks more to begin with, and \Method{} helps it at every ratio.

Another value of the cut would not solve the problem. We used the labels to find the best cut for every target of DIFO and DIFO++. Its median is 0.51 of an average class at a ratio of 1, 0.14 at a ratio of 20 and 0.07 at 50, so a value that is fixed in advance must be wrong for some tails. Even the best cut makes errors, because on 71 of the 72 targets at a ratio of 20 some present class lies below an absent one. The evidence test works with the same threshold throughout. Where it fails, the rare classes have too few images. By Main Theorem~\ref{thm:support}, more images would reduce the sampling error.

Complete targets stay untouched up to a ratio of 10. The gate of \Method{} then opens by mistake on 3 of 36 targets at a ratio of 20 and on 9 at both 50 and 100, all of them Clipart targets. That of \mbox{\Method{}-H} opens on 19 targets at a ratio of 20 and on all 36 from 50 on.

\subsection{Small targets and the number of present classes}
For Main Fig.~\ref{fig:analysis}(c) we computed the evidence on a random part of the target, with five draws per task, and applied the resulting support to the whole target. One or two images per present class are not enough. The test then deletes many present classes, and the correction lowers the accuracy (\cref{tab:s-size}). With five images the overall gain is no longer negative, and with 20 it is within one point of its value on the full target, so a deployed model can run the test early.

\Cref{tab:s-kt} gives the numbers behind Main Fig.~\ref{fig:when}(c), where the number of present classes varies. DIFO gains 17.9 points when 10 of the 65 classes are present and loses 0.2 when 40 are. With more classes present, the host leaks less and the VLM has more classes to miss. \mbox{\Method{}-H} does not have the second problem and is the better choice from 25 classes on. If only a few classes are likely to be missing, we would keep the host or use \mbox{\Method{}-H}.

\subsection{\mbox{VisDA-C} by class}
\Cref{tab:s-visda} splits the \mbox{VisDA-C} results of \cref{tab:s-dn} by class. Averaged over the hosts, the recall of every class rises in both directions, by 1.0 to 40.3 points. The largest gain is on synthetic knives. \mbox{ProDe-V} recognised none of them before the correction and 99.2\% afterwards, so its posteriors favoured the class once the absent ones were removed.
\begin{table*}[t]
\centering\footnotesize\setlength{\tabcolsep}{4.4pt}
\caption{\textbf{Averaged over the hosts, \Method{} raises the recall of every present \mbox{VisDA-C} class; synthetic knives gain most.}\\ Recall (\%) of the six present classes before and after correction}
\label{tab:s-visda}
\begin{threeparttable}
\begin{tabular*}{\textwidth}{@{\extracolsep{\fill}}l cccccc c cccccc c@{}}
\toprule
& \multicolumn{7}{c}{S$\to$R} & \multicolumn{7}{c}{R$\to$S} \\
\cmidrule(lr){2-8}\cmidrule(l){9-15}
Method & plane & bicycle & bus & car & horse & knife & Mean & plane & bicycle & bus & car & horse & knife & Mean \\
\midrule
SHOT & 88.8 & 68.9 & 62.7 & 24.0 & 76.6 & \phantom{0}5.4 & 54.4 & \phantom{0}46.7 & \phantom{0}79.2 & 40.6 & 57.1 & \phantom{0}99.6 & 26.3 & 58.3 \\
\mbox{CoWA-JMDS} & 88.8 & 51.2 & 64.7 & 34.8 & 78.4 & \phantom{0}8.1 & 54.3 & \phantom{0}48.4 & \phantom{0}67.9 & 30.2 & 60.1 & \phantom{0}99.9 & 27.1 & 55.6 \\
TPDS & 97.1 & 90.1 & 89.9 & 46.9 & 95.3 & \phantom{0}1.6 & 70.1 & \phantom{0}96.2 & 100.0 & 51.8 & 83.8 & 100.0 & 29.3 & 76.9 \\
\mbox{ProDe-V} & 97.9 & 90.1 & 19.6 & 15.9 & 97.7 & 93.2 & 69.0 & \phantom{0}99.7 & 100.0 & 16.5 & 60.9 & \phantom{0}99.7 & \phantom{0}0.0 & 62.8 \\
DIFO & 97.7 & 83.3 & 89.4 & 57.2 & 94.9 & 97.2 & 86.6 & \phantom{0}99.0 & \phantom{0}99.6 & 27.7 & 80.5 & \phantom{0}77.9 & 82.3 & 77.8 \\
DIFO++ & 98.0 & 86.9 & 90.4 & 64.8 & 94.6 & 98.1 & 88.8 & \phantom{0}98.7 & 100.0 & 36.8 & 86.7 & \phantom{0}99.9 & 78.2 & 83.4 \\
\midrule
SHOT + \Method{} (ours) & 92.8 & 79.9 & 77.4 & 44.2 & 83.0 & \phantom{0}6.2 & 63.9 & \phantom{0}63.5 & \phantom{0}99.3 & 51.0 & 65.3 & 100.0 & 49.6 & 71.5 \\
\mbox{CoWA-JMDS} + \Method{} (ours) & 95.6 & 65.8 & 70.5 & 56.9 & 81.5 & 10.2 & 63.4 & \phantom{0}63.1 & \phantom{0}80.9 & 39.8 & 68.6 & \phantom{0}99.9 & 77.2 & 71.6 \\
TPDS + \Method{} (ours) & 97.9 & 94.1 & 94.3 & 69.3 & 97.6 & \phantom{0}1.6 & 75.8 & \phantom{0}98.4 & 100.0 & 56.8 & 86.4 & 100.0 & 61.5 & 83.9 \\
\mbox{ProDe-V} + \Method{} (ours) & 98.5 & 93.4 & 51.2 & 34.0 & 98.5 & 94.7 & 78.4 & 100.0 & 100.0 & 22.9 & 64.5 & \phantom{0}99.8 & 99.2 & 81.1 \\
DIFO + \Method{} (ours) & 98.5 & 92.5 & 93.2 & 73.0 & 96.2 & 98.0 & 91.9 & 100.0 & \phantom{0}99.8 & 40.1 & 82.2 & \phantom{0}99.4 & 98.6 & 86.7 \\
DIFO++ + \Method{} (ours) & 98.6 & 94.1 & 94.0 & 78.1 & 96.2 & 98.8 & 93.3 & \phantom{0}98.9 & 100.0 & 55.8 & 87.9 & 100.0 & 98.6 & 90.2 \\
\bottomrule
\end{tabular*}
\begin{tablenotes}[flushleft]\footnotesize\setlength{\labelsep}{0pt}\scriptspace=0pt
\item S: synthetic, R: real. Six of the twelve classes are present.
\end{tablenotes}
\end{threeparttable}
\end{table*}

\subsection{More published results}
Main Table~\ref{tab:oh} lists the published means of the hosts that we run and of three further methods that use a VLM. HCL~\cite{huang2021hcl}, AaD~\cite{yang2022aad}, UCon-SFDA~\cite{xu2025ucon} and Co-learn++ with CLIP~\cite{zhang2024colearnpp} report 79.6 to 80.3\% on the same protocol. The highest published value that we know of is 93.4\% for ViLAaD++~\cite{tarashima2025vilaad} with CLIP ViT-L/14 at 336 pixels; with our \mbox{ViT-B/32} it reaches 88.2\%. Both runs switch the balance term off, because the target is known to be partial-set.

\section{SFDA methods and missing classes}\label{sec:taxonomy}
\Cref{tab:s-taxonomy} groups SFDA methods by their main idea. Two of the seven groups have no step for missing classes. In the others, some methods change the balance term, drop classes with few images, or lower the weight of classes that the target claims with little confidence, all during training. Those that drop classes have to be told that some are missing, except DADA~\cite{wang2025dada}, which infers the missing classes from the number of confident predictions. A recent framework trains the model to forget the classes that exist only in the source~\cite{wu2026unlearning}. None corrects predictions after adaptation. \Method{} does so from the outputs of the host and the VLM, so it can be added to any of them.
\begin{table*}[t]
\centering\footnotesize\setlength{\tabcolsep}{4pt}
\caption{\textbf{Apart from \Method{}, few SFDA methods act on missing classes, and all of these do so during training.}\\ Seven families of SFDA methods and how they treat missing classes}
\label{tab:s-taxonomy}
\begin{threeparttable}
\begin{tabular*}{\textwidth}{@{\extracolsep{\fill}}L{0.14\textwidth}L{0.19\textwidth}L{0.215\textwidth}lL{0.09\textwidth}L{0.225\textwidth}@{}}
\toprule
Family & Idea & Examples & VLM & Partial-set & Missing classes \\
\midrule
Information maximisation & confident and diverse predictions, clustering pseudo-labels & SHOT~\cite{liang2020shot}, SHOT++~\cite{liang2022shotpp} & no & yes & balance term off, pruning \\
\addlinespace[2pt]
Neighbourhood structure & consistency among nearest neighbours & NRC~\cite{yang2021nrc}, AaD~\cite{yang2022aad} & no & AaD & -- \\
\addlinespace[2pt]
Contrast and memory & contrast views or earlier models & HCL~\cite{huang2021hcl}, AdaContrast~\cite{chen2022adacontrast} & no & no & -- \\
\addlinespace[2pt]
Reliability weighting & weight images by confidence & \mbox{CoWA-JMDS}~\cite{lee2022cowa}, UCon~\cite{xu2025ucon} & no & both & classes with low counts dropped if told (\mbox{CoWA-JMDS}) \\
\addlinespace[2pt]
Universal and open-set & detect unknown classes & USFDA~\cite{kundu2020usfda}, UMAD~\cite{liang2021umad}, GLC~\cite{qu2023glc}, LEAD~\cite{qu2024lead}, DADA~\cite{wang2025dada}, LFM~\cite{li2026lfm} & LFM & yes & balance term flattened (UMAD), classes down-weighted (GLC) or dropped by count (DADA) \\
\addlinespace[2pt]
Imbalance-aware & handle skewed targets & ISFDA~\cite{li2021isfda}, Penalized Diversity~\cite{rafiee2025pd} & no & no & balance term reweighted \\
\addlinespace[2pt]
VLM-guided & distil or denoise a VLM & Co-learn++~\cite{zhang2024colearnpp}, DIFO~\cite{tang2024difo}, \mbox{ProDe-V}~\cite{tang2025prode}, DUET~\cite{lee2025duet}, VSFOT~\cite{han2026vsfot}, DIFO++~\cite{tang2026difopp}, CausalDA~\cite{tang2026causalda}, ViLAaD++~\cite{tarashima2025vilaad} & yes & all but DUET and VSFOT & balance term off if told (ViLAaD++) \\
\midrule
\Method{} (ours) & post-hoc correction of any host & this paper & as judge & yes & tested, then prior estimated \\
\bottomrule
\end{tabular*}
\begin{tablenotes}[flushleft]\footnotesize\setlength{\labelsep}{0pt}\scriptspace=0pt
\item VLM tells whether a method uses a vision--language model, and Partial-set whether the original papers report partial-set results. A dash in the last column means that the method has no step for missing classes.
\end{tablenotes}
\end{threeparttable}
\end{table*}

\end{document}